\documentclass[10pt,twocolumn,letterpaper]{article}
\usepackage[pagenumbers]{cvpr}

\usepackage{booktabs}
\usepackage{colortbl}
\usepackage{graphicx}
\usepackage{multirow}
\usepackage{tabularx}

\definecolor{cvprblue}{rgb}{0.21,0.49,0.74}
\usepackage[pagebackref,breaklinks,colorlinks,allcolors=cvprblue]{hyperref}

\def\confName{CVPR}
\def\confYear{2027}

\title{NaviDrive: Navigation Reasoning with Intent-Specific Experts for \\ End-to-End Autonomous Driving}

\author{
Jungho Kim$^{1*}$ \quad Jiyong Oh$^{1*}$ \quad Seunghoon Yu$^{1*}$ \quad Heecheol Yoo$^{1*}$ \quad Jeongseok Moon$^{1}$\\
Geonho Bang$^{1}$ \quad Sungoh Jeong$^{2}$ \quad Soonmin Hwang$^{2}$ \quad Jun Won Choi$^{1\dagger}$\\[3pt]
$^{1}$Seoul National University \qquad $^{2}$Hanyang University\\
{\tt\small \href{https://iamjiyong.github.io/NaviDrive-Page/}{https://iamjiyong.github.io/NaviDrive-Page/}}
}

\begin{document}
\maketitle
{\renewcommand{\thefootnote}{\fnsymbol{footnote}}\footnotetext[1]{Equal contribution.}\footnotetext[2]{Corresponding author.}}
\begin{abstract}
End-to-end (E2E) autonomous driving has advanced rapidly, with growing
emphasis on ensuring driving safety. However, reaching a destination
along a prescribed route also requires navigation reasoning, such as
choosing the right lane well before an upcoming turn, which has been
largely overlooked as an explicit decision in E2E planning. To this end,
we propose \textbf{NaviDrive}, an E2E framework that first decides the
navigation intent and then plans the trajectory to realize it.
Specifically, \textit{IntentGuide} predicts a navigation meta-action
from the standard-definition (SD) route and sensor observations, and
\textit{IntentExpert} executes it with a dedicated trajectory expert
under \textit{Safety Guardrail}. Furthermore, to address the scarcity of lane
changes and turns in real-world logs, \textit{Counterfactual Navigation
Augmentation} renders photorealistic demonstrations of the maneuvers
required under alternative lanes or routes.
As a result, NaviDrive achieves state-of-the-art performance, with a
RouteDS of \textbf{74.4} in closed-loop evaluation on Odyssey and an
EPDMS of \textbf{90.8} in open-loop evaluation on NAVSIM.
\end{abstract}

\section{Introduction}
\label{sec:introduction}
Autonomous driving requires a vehicle to reach its destination along a prescribed route while interacting safely with surrounding traffic. Traditional modular systems address this task through separately developed perception~\cite{detr3d,bevformer},
  prediction~\cite{mtr,rpred}, and planning~\cite{pdm,carplan} modules, leaving downstream decisions vulnerable to errors propagated across modules. To address this limitation, end-to-end (E2E) autonomous driving adopts a unified learning framework that takes sensor
  observations and navigation guidance as input and directly produces driving trajectories~\cite{uniad,vad}. Trained on large-scale expert demonstrations, E2E models learn driving actions that account for surrounding traffic and follow the given navigation guidance.

\begin{figure}[t]
      \centering
      \includegraphics[width=\linewidth]{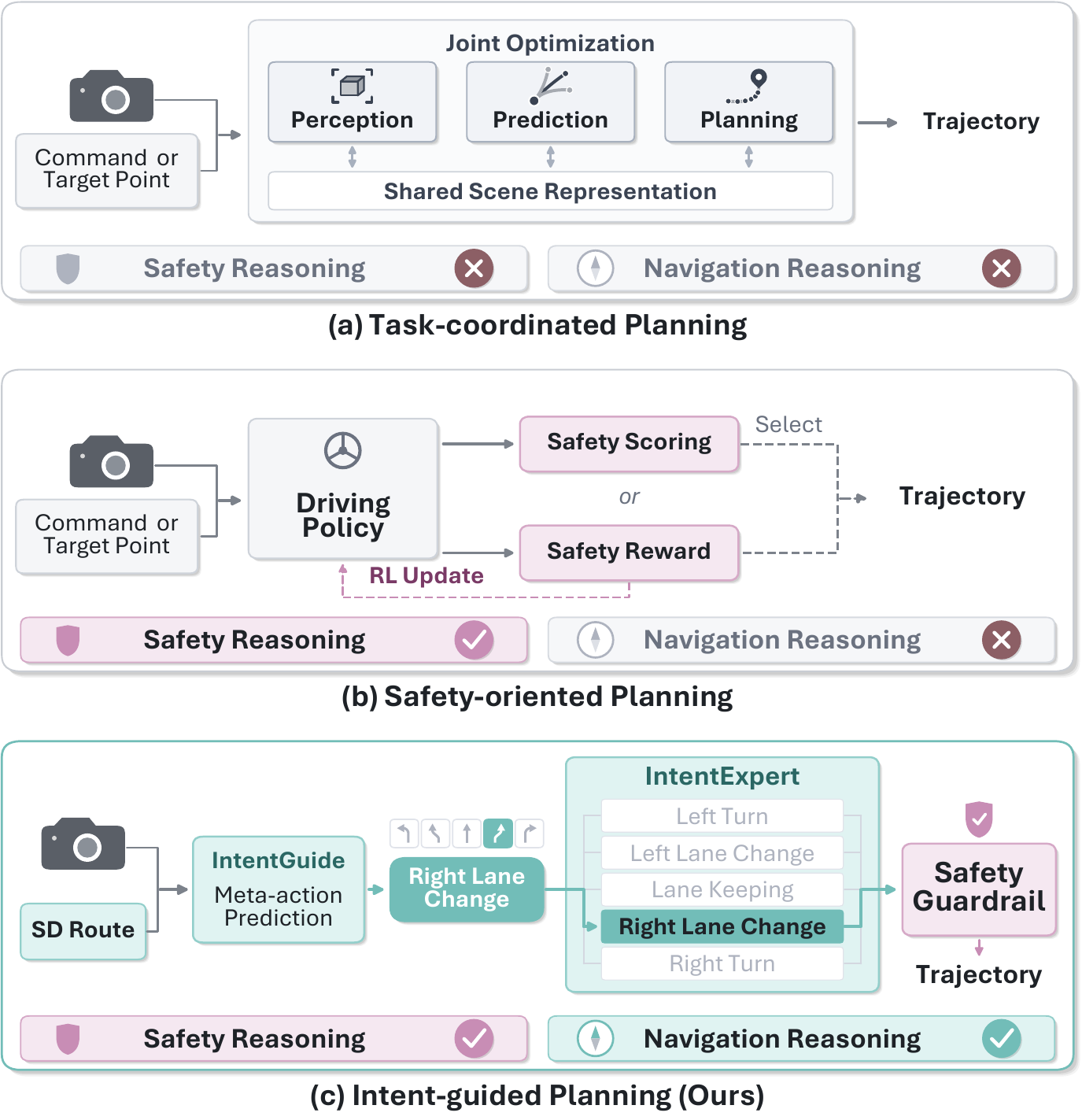}
      \caption{\textbf{Comparison of E2E driving approaches.} 
        (a) Task-coordinated planning jointly learns scene representations without explicit safety or navigation reasoning. (b) Safety-oriented planning incorporates safety reasoning while leaving navigation reasoning implicit. (c) NaviDrive integrates explicit navigation reasoning with safety reasoning, guiding intent-specific trajectory experts and filtering out candidates predicted to be unsafe.
        }
      \label{fig:intro1}
  \end{figure}

Within this paradigm, existing E2E research has primarily focused on improving planning quality and driving safety. Task-coordinated planning jointly optimizes perception, prediction, and planning to align scene representations with the driving objective~\cite{uniad,vad,ppad,paradrive,sparsedrive,drivetransformer}, as illustrated in Figure~\ref{fig:intro1}(a). Safety-oriented planning further accounts for potential risks by evaluating candidate trajectories against safety criteria~\cite{hydramdp,gtrs,drivor,safedrive,ipad,wote,drivesuprim} or fine-tuning policies with safety-related rewards~\cite{diffusiondrivev2,recogdrive,worldrft,autovla,autodrivep3}, as shown in Figure~\ref{fig:intro1}(b). In contrast, the navigation capabilities of E2E models have received limited attention. Most driving benchmarks provide navigation guidance as high-level commands~\cite{navsim,nuscenes,waymoe2e,hugsim} or nearby target points~\cite{carla,bench2drive}. Commands such as ``turn right'' can be ambiguous at successive exits, whereas target points typically rely on lane-level route information derived from high-definition (HD) maps, which are costly to build and maintain.

Reaching a destination on complex road networks therefore requires navigation guidance that does not rely on HD maps. Standard-definition (SD) maps offer a practical alternative by providing road-level routes at scale~\cite{drive360,maplite,odyssey}. Accordingly, recent studies have adopted SD routes to guide E2E driving models~\cite{amini2019variational,navigscene,sdroutefusion,onr,sngvla}. However, SD routes provide only road-level guidance without specifying which lanes to follow or when to change lanes. Therefore, E2E models must infer the appropriate lane-level maneuvers from sensor observations and SD-route information. This poses a challenge for conventional E2E planners, which typically predict trajectories only a few seconds ahead. For instance, a lane change required for an upcoming turn may need to be initiated well before the turn enters the trajectory prediction horizon. Consequently, effective navigation along SD routes requires explicit reasoning about upcoming maneuvers beyond the short-term planning horizon.

In this paper, we propose \textbf{NaviDrive}, an E2E driving framework that explicitly reasons about navigation intent before trajectory planning. As illustrated in Figure~\ref{fig:intro1}(c), NaviDrive adopts a hierarchical decision-making process consisting of three stages. First, it determines the navigation intent required to follow the prescribed SD route. Second, it generates trajectories that execute the intended maneuver while accounting for surrounding traffic conditions. Finally, the Safety Guardrail filters out unsafe trajectory candidates to ensure safe execution. This hierarchy is implemented through two modules, \textit{IntentGuide} and \textit{IntentExpert}, and further supported by \textit{Counterfactual Navigation Augmentation} (CFN Aug) during training.

\textit{IntentGuide} infers navigation intent using sensor observations and SD-route information, determining the maneuver required to follow the prescribed route. We represent this decision with five navigation meta-actions: \textit{left turn, left lane change, lane keeping, right lane change}, and \textit{right turn}. These meta-actions capture only the route-driven decision, which depends on the road structure and the prescribed route rather than on surrounding traffic. The predicted meta-action activates the corresponding expert in \textit{IntentExpert}, which then executes the intended action under current traffic conditions, including traffic-dependent responses such as braking and yielding. 
Beyond guiding trajectory generation, the explicit intent enables NaviDrive to signal upcoming maneuvers to surrounding road users via turn indicators before execution, a capability largely overlooked by trajectory-only E2E planners.

\begin{figure}[t]
    \centering
    \includegraphics[width=0.95\linewidth]{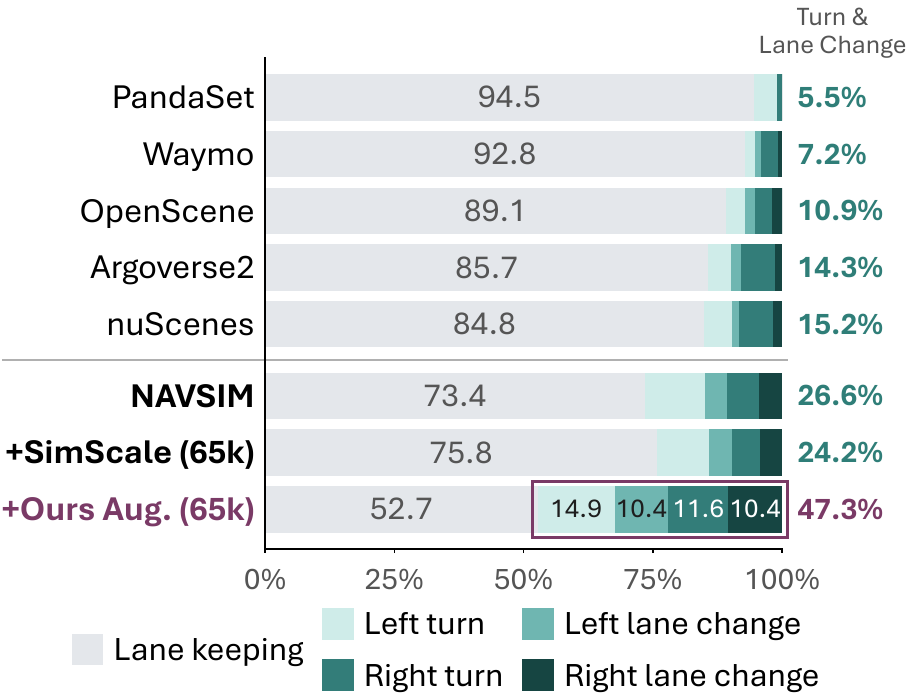}
\caption{\textbf{Distribution of navigation meta-actions.} Existing driving datasets are dominated by lane keeping. Unlike SimScale~\cite{simscale}, our augmentation substantially increases the proportion of lane changes and turns, alleviating this imbalance.}
\vspace{-10pt}
    \label{fig:intro2}
\end{figure}

\textit{IntentExpert} executes the predicted navigation intent using two types of trajectory experts: dedicated experts and a generalist expert. Each dedicated expert employs a separate planning decoder trained on samples of a specific meta-action, allowing it to specialize in the motion patterns associated with that maneuver (e.g., lateral shifts for lane changes and curved trajectories for turns). In contrast, the generalist expert is trained on samples of all meta-actions and generates trajectories without committing to a particular maneuver. IntentExpert selects the dedicated expert corresponding to the predicted meta-action and falls back to the generalist expert when the prediction confidence is low, following the principle of confidence-gated decision routing~\cite{jev_confidence}. Finally, the Safety Guardrail evaluates the generated trajectory candidates for collision risk and drivable-area compliance, selecting the candidate with the highest imitation score among those deemed safe.

Learning effective navigation reasoning is further challenged by the imbalance in real-world driving demonstrations. As shown in Figure~\ref{fig:intro2}, lane keeping dominates existing driving datasets~\cite{nuscenes,openscene,waymo,argoverse2,pandaset}, while lane changes and turns are substantially underrepresented. To address this imbalance, we introduce CFN Aug, which generates alternative driving scenarios requiring navigation maneuvers not demonstrated in the original driving logs. Specifically, CFN Aug modifies the ego vehicle's lane or the prescribed SD route within a recorded driving scene, creating counterfactual situations in which different lane changes or turns are required to reach the destination. Using 3D Gaussian Splatting (3DGS)~\cite{gaussiansplatting,mtgs}, CFN Aug renders camera observations from these modified scenarios and pairs them with corresponding navigation meta-action labels and route-following trajectories. This enables NaviDrive to learn navigation decisions from diverse route-dependent situations that are rarely encountered in the original demonstrations.

We evaluate NaviDrive on Odyssey~\cite{odyssey}, a long-horizon closed-loop benchmark under SD-route guidance, and NAVSIM~\cite{navsim}.
On Odyssey, NaviDrive outperforms the previous best method by a substantial margin of \textbf{20.0} RouteDS points and achieves a Pre-Lane Change Score of \textbf{93.0}, suggesting that explicit navigation reasoning enables the vehicle to prepare for upcoming turns in advance.
NaviDrive also achieves a state-of-the-art EPDMS of \textbf{90.8} on NAVSIM.

Our main contributions are summarized as follows:
\begin{itemize}
    \item We present NaviDrive, which closes the gap between road-level routes and lane-level maneuvers by elevating navigation intent to an explicit decision of the planner.
    \item We propose a hierarchical decision scheme that first decides the navigation intent required by the SD route, then executes it with a dedicated trajectory expert, or with a generalist expert when the intent is uncertain, and finally selects a safe trajectory with the Safety Guardrail.
    \item We introduce Counterfactual Navigation Augmentation, which changes the ego lane or the SD route to generate route-grounded counterfactual scenarios and renders photorealistic demonstrations of the maneuvers they require.
    \item NaviDrive achieves a new state of the art on Odyssey and NAVSIM. Its explicit navigation reasoning guides the vehicle into the correct lane well ahead of upcoming turns.
\end{itemize}

\section{Related Work}
\label{sec:related}

\subsection{End-to-End Planning}
E2E planners map onboard sensor observations to future trajectories.
Task-coordinated planners such as UniAD~\cite{uniad} jointly learn perception, prediction, and planning from expert demonstrations in a planning-oriented manner~\cite{vad,paradrive,drivetransformer,sparsedrive}.
Beyond imitation, trajectory scoring methods~\cite{hydramdp,gtrs,wote,drivesuprim,drivor} learn to evaluate candidate trajectories for safety.
Building on trajectory scoring, SafeDrive~\cite{safedrive} performs fine-grained safety reasoning to identify agent- and timestep-level risks.
Reinforcement learning methods~\cite{recogdrive,worldrft,autovla} incorporate safety criteria into policy optimization, and DiffusionDriveV2~\cite{diffusiondrivev2} prioritizes high-reward trajectories over low-quality modes.

\subsection{Route Guidance with SD Maps}
Route information is typically given as directional commands~\cite{uniad,vad,hydramdp,diffusiondrive} or target points~\cite{transfuser,tcp,hiddenbiases}.
In contrast, low-cost SD maps provide explicit route guidance with road-level information~\cite{drive360,amini2019variational,maplite,navigscene,sngvla,odyssey}.
ONR~\cite{onr} associates the SD route with lanes perceived by onboard sensors, refining road-level guidance down to individual lanes.
SD-RouteFusion~\cite{sdroutefusion} uses the SD route as a long-horizon prior for camera-based ego-trajectory prediction, gating between route-led and image-led hypotheses for robustness to route errors.

\subsection{Discrete Modeling for Planning}
Meta-action planners predict high-level driving actions before trajectory generation~\cite{drivevlm,drivemlm,drivelm,drivema}.
Senna~\cite{senna} predicts lateral (e.g., left, straight) and longitudinal (e.g., accelerate, stop) meta-actions to guide E2E planning, using a VLM.
Mixture-of-experts planners branch planning into situation-specific experts~\cite{situational,carplan,geminus,emoeplanner}.
ARTEMIS~\cite{artemis} learns expert gating through the planning loss, so that experts implicitly specialize to the driving context.
DriveMoE~\cite{drivemoe} classifies driving skills (e.g., merging, overtaking) to select experts, mitigating mode averaging.
NaviDrive instead classifies route-driven decisions into navigation meta-actions (e.g., lane change, turn) to select experts that handle traffic-dependent responses.

\subsection{Data Augmentation for Autonomous Driving}
DriveSuprim~\cite{drivesuprim} and GTRS~\cite{gtrs} use rotation-based view augmentation to make trajectory scoring robust to rare headings.
RAP~\cite{rap} extends training data with other agents' trajectories, rendering annotated 3D boxes and map polylines into camera views via lightweight rasterization.
SimScale~\cite{simscale} improves robustness to state deviations by learning to plan from perturbed ego states, using photorealistic 3DGS renderings.
ReconDreamer-RL~\cite{recondreamerrl} modifies logged future trajectories with a customized generator to diversify ego actions (e.g., lane change, sharp turn).
NaviDrive instead varies the driving conditions (i.e., ego lane and SD route) to augment navigation intents, each paired with its lane-change or turning action.

\begin{figure*}[t]
    \centering
    \includegraphics[width=1.0\textwidth]
            {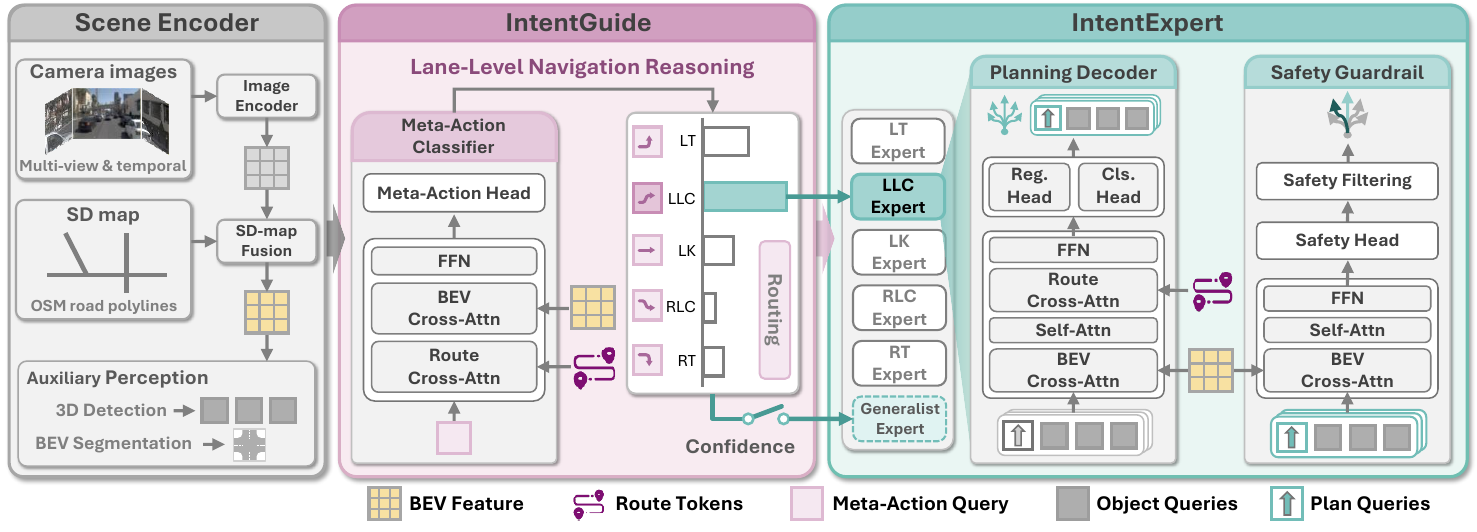}
    \caption{\textbf{Overall architecture of NaviDrive.} The Scene Encoder fuses multi-view images and SD-map polylines into BEV features. IntentGuide predicts a meta-action and its confidence from the SD route and BEV features. IntentExpert generates candidate trajectories with the corresponding expert, or the generalist expert under low confidence. The Safety Guardrail filters out candidates predicted to be unsafe and selects the one with the highest imitation score.}
    \label{fig:overall_archi}
    \vspace{-9pt}
\end{figure*}

\section{NaviDrive}

\subsection{Overview}

NaviDrive is an E2E autonomous driving framework that translates global route guidance into local trajectories by inferring navigation meta-actions.
As shown in Figure~\ref{fig:overall_archi}, NaviDrive consists of three components: the Scene Encoder, IntentGuide, and IntentExpert.
The Scene Encoder constructs bird’s-eye-view (BEV) features from sensor inputs and SD-map information.
IntentGuide infers a navigation meta-action by jointly processing the route and BEV features.
IntentExpert generates the final trajectory using an expert selected by the predicted meta-action, with the Safety Guardrail filtering out candidates predicted to be unsafe.

\subsection{Scene Encoder}
\label{sec:NaviDrive_SceneEncoder}

The Scene Encoder constructs a unified BEV feature map from multi-view camera inputs.
An image backbone~\cite{vit} extracts features from each view, which are lifted into BEV by sampling them at projected 3D points~\cite{simplebev}.
Learnable BEV queries aggregate these sampled features through cross-attention, yielding a BEV feature map.
SD-map information is then injected into the BEV features, providing road-level context for interpreting the prescribed route within the surrounding road layout.
Rasterized SD-map polylines are encoded into a feature grid with a convolutional network, and deformable cross-attention integrates this grid with the BEV features.
Subsequently, a temporal transformer fuses the resulting BEV map with those of past frames, applying spatial attention within each frame and temporal attention across frames to produce the final BEV feature map $F_{\mathrm{BEV}}$.
Lastly, the Scene Encoder conducts 3D object detection and BEV segmentation using $F_{\mathrm{BEV}}$ to enhance the learned BEV representation.

\subsection{IntentGuide}
\label{sec:NaviDrive_IntentGuide}

IntentGuide focuses on lane-level navigation reasoning, mapping the global route to one of five navigation meta-actions: \textit{left turn, left lane change, lane keeping, right lane change}, and \textit{right turn}.

\paragraph{Navigation Meta-action Label Generation.}
We apply a rule-based procedure to HD vector maps and logged expert trajectories to assign each frame a meta-action label $\alpha$ from $\mathcal{A} = \{\mathrm{LT}, \mathrm{LLC}, \mathrm{LK}, \mathrm{RLC}, \mathrm{RT}\}$.
We identify turns when the vehicle's cumulative heading change at an intersection exceeds a threshold.
For lane changes, we assign labels by tracking the vehicle's lane over time and checking whether its lateral displacement exceeds a threshold.
All remaining frames receive lane-keeping labels.
Details are provided in the supplement.

\paragraph{Navigation Meta-action Prediction.}
IntentGuide takes the SD route as an ego-centric polyline sampled at 1\,m intervals over the next 120\,m.
We encode each non-overlapping group of five consecutive points into a route segment token using a pointwise MLP followed by max pooling.
IntentGuide uses a transformer decoder to update a learnable meta-action query by applying route cross-attention to the route segment tokens and BEV cross-attention to \(F_{\mathrm{BEV}}\).
An MLP followed by softmax converts the resulting meta-action query into a probability distribution $\{p_\alpha\}_{\alpha \in \mathcal{A}}$ for expert selection in IntentExpert.

\subsection{IntentExpert}
\label{sec:NaviDrive_intentexpert}

IntentExpert generates candidate trajectories using an expert selected according to the predicted meta-action distribution.
The Safety Guardrail then selects the final plan by filtering out candidates with collision or off-road risks and choosing the remaining candidate with the highest imitation score.

\paragraph{Intent-guided Expert Selection.}
IntentExpert comprises five dedicated experts $\{E_\alpha\}_{\alpha \in \mathcal{A}}$ and one generalist expert $E_{\mathrm{gen}}$.
Each $E_\alpha$ specializes in trajectory generation for its corresponding meta-action $\alpha$, while $E_{\mathrm{gen}}$ serves as a fallback when the predicted meta-action is uncertain, reducing reliance on a potentially incorrect prediction.
We train each $E_\alpha$ only on samples labeled $\alpha$, and $E_{\mathrm{gen}}$ on samples from all meta-action categories.

At inference, we compute a confidence score $C$ to decide whether to use $E_{\mathrm{gen}}$ as a fallback.
The score quantifies the certainty of the navigation intent based on the predicted meta-action probability distribution.
Inspired by Jev~\cite{jev_confidence}, we define
\begin{equation}
C =
\max\left\{
0,\;
1-\frac{1}{Z}
\sum_{\alpha \in \mathcal{A}}
p_\alpha \left|\ell_\alpha-\ell_{\alpha^\star}\right|
\right\},
\label{eq:meta_action_confidence}
\end{equation}
where $\alpha^\star = \arg\max_{\alpha \in \mathcal{A}} p_\alpha$ is the most probable meta-action, $\ell_\alpha$ is the directional level assigned to meta-action $\alpha$, and $Z>0$ is a normalization constant.
We assign levels $(\ell_{\mathrm{LT}}, \ell_{\mathrm{LLC}}, \ell_{\mathrm{LK}}, \ell_{\mathrm{RLC}}, \ell_{\mathrm{RT}}) = (-2,-1,0,1,2)$.
Confidence is high when probability is concentrated on a single meta-action and low when it is spread across multiple meta-actions.
Confidence decreases more when probability is assigned to meta-actions whose levels $\ell_{\alpha}$ differ more from $\ell_{\alpha^\star}$.
We select the expert according to
\begin{equation}
E_{\mathrm{selected}} =
\begin{cases}
E_{\alpha^\star}, & C \ge \tau,\\
E_{\mathrm{gen}}, & C < \tau,
\end{cases}
\end{equation}
where $\tau$ is a confidence threshold.

\paragraph{Expertized Trajectory Generation.}
Each expert consists of a separate planning decoder, trajectory regression head, and imitation classification head.
To model interactions between candidate ego motions and surrounding objects, each decoder adopts Sparse World Network (SWNet)~\cite{safedrive}.
We first initialize plan queries from predefined trajectory anchors and construct one world per plan query by concatenating it with the object queries.
Within each world, the decoder updates the plan query and object queries through BEV cross-attention and self-attention.
Each plan query additionally attends to route segment tokens to incorporate route guidance into trajectory generation.
The updated plan and object queries are then decoded into candidate ego trajectories with classification scores and future motions of surrounding objects, respectively.

\paragraph{Safety Guardrail.}
The Safety Guardrail adopts the architecture of the planning decoder but omits route cross-attention, as the safety targets of a trajectory depend on the surrounding scene rather than the prescribed route.
To reason about fine-grained safety~\cite{safedrive}, the Safety Guardrail predicts no at-fault collision (NC) and drivable area compliance (DAC) scores, along with pair-wise NC (PwNC) and time-wise DAC (TwDAC) scores.
We filter out candidates if any predicted safety score falls below its corresponding threshold.
Among the remaining candidates, we select the trajectory with the highest imitation score as the final plan.

\subsection{Loss Function}

NaviDrive is trained end-to-end by minimizing a weighted sum of task-specific losses:
\begin{equation}
\begin{aligned}
\mathcal{L} ={}&
\lambda_{\mathrm{det}}\mathcal{L}_{\mathrm{det}}
+ \lambda_{\mathrm{seg}}\mathcal{L}_{\mathrm{seg}}
+ \lambda_{\mathrm{meta}}\mathcal{L}_{\mathrm{meta}} \\
&+ \lambda_{\mathrm{plan}}\mathcal{L}_{\mathrm{plan}}
+ \lambda_{\mathrm{mot}}\mathcal{L}_{\mathrm{mot}}
+ \lambda_{\mathrm{safe}}\mathcal{L}_{\mathrm{safe}},
\end{aligned}
\end{equation}
where each coefficient $\lambda$ controls the contribution of its corresponding loss term.
We use $\mathcal{L}_{\mathrm{det}}$ for 3D object detection and $\mathcal{L}_{\mathrm{seg}}$ for BEV segmentation.
Navigation meta-action prediction uses a focal loss~\cite{focalloss}, denoted by $\mathcal{L}_{\mathrm{meta}}$.
The planning objective $\mathcal{L}_{\mathrm{plan}}$ combines trajectory regression and imitation-score prediction losses, while $\mathcal{L}_{\mathrm{mot}}$ supervises object-motion prediction.
Finally, $\mathcal{L}_{\mathrm{safe}}$ covers the Safety Guardrail's scene-level NC and DAC scores and fine-grained PwNC and TwDAC scores.

\definecolor{navidriverow}{RGB}{232,246,243}
\begin{table*}[t]
    \centering
    \caption{\textbf{Closed-loop driving performance on Odyssey.}
    Baselines are trained on \texttt{navtrain} and only NaviDrive additionally uses CFN Aug data.
    SafeDrive$^{*}$ selects the final trajectory by imitation score after safety filtering.}
    \label{tab:odyssey_comparison}
    \small
    \setlength{\tabcolsep}{4pt}
    \renewcommand{\arraystretch}{1.0}
    \resizebox{0.9\textwidth}{!}{%
    \begin{tabular}{l|*{7}{c}|*{7}{c}}
        \toprule
        \multirow{2}{*}{Method}
        & \multicolumn{7}{c|}{Non-reactive traffic}
        & \multicolumn{7}{c}{Reactive traffic} \\
        \cmidrule(lr){2-8}\cmidrule(lr){9-15}
        & RouteDS$\uparrow$ & RC & SDC & PLCA & PLCS
        & $P_{\mathrm{col}}$ & $P_{\mathrm{off}}$
        & RouteDS$\uparrow$ & RC & SDC & PLCA & PLCS
        & $P_{\mathrm{col}}$ & $P_{\mathrm{off}}$ \\
        \midrule[\heavyrulewidth]
        LTF~\cite{transfuser}
        & 20.1 & \textbf{99.1} & 95 & 57.1 & 56.1 & 0.43 & 0.63
        & 23.0 & \textbf{99.3} & 93 & 53.6 & 52.6 & 0.48 & 0.63 \\
        ReCogDrive~\cite{recogdrive}
        & 21.5 & 53.5 & 83 & 74.4 & 55.8 & 0.69 & 0.83
        & 26.3 & 55.9 & 84 & 75.6 & 56.7 & 0.77 & 0.83 \\
        DiffusionDrive~\cite{diffusiondrive}
        & 35.9 & 96.1 & \textbf{100} & 82.0 & 80.5 & 0.51 & 0.76
        & 41.0 & 97.6 & \textbf{100} & 81.2 & 80.2 & 0.57 & 0.76 \\
        DrivoR~\cite{drivor}
        & 36.5 & 83.6 & 90 & 72.8 & 66.0 & 0.65 & 0.86
        & 41.4 & 82.9 & 89 & 71.8 & 66.0 & 0.74 & 0.88 \\
        SafeDrive~\cite{safedrive}
        & 44.4 & 84.7 & 82 & 75.0 & 69.8 & 0.75 & 0.89
        & 48.9 & 83.6 & 79 & 73.8 & 69.5 & 0.85 & 0.89 \\
        SafeDrive$^{*}$~\cite{safedrive, odyssey}
        & 54.4 & 93.6 & 96 & 76.7 & 72.7 & 0.74 & 0.90
        & 56.1 & 91.0 & 96 & 77.7 & 74.1 & 0.79 & 0.89 \\
        \midrule[0.1pt]
        \rowcolor{navidriverow}
        \textbf{NaviDrive (Ours)}
        & \textbf{74.4} & 98.8 & \textbf{100} & \textbf{94.7} & \textbf{93.0} & \textbf{0.81} & \textbf{0.97}
        & \textbf{78.1} & 98.8 & 99 & \textbf{93.6} & \textbf{93.0} & \textbf{0.86} & \textbf{0.97} \\
        \bottomrule
    \end{tabular}%
    }
    \vspace{-8pt}
\end{table*}

\begin{table}[t]
    \centering
    \small
    \renewcommand{\arraystretch}{0.65}
    \setlength{\tabcolsep}{4pt}
    \caption{
    \textbf{Closed-loop performance on 217 HUGSIM scenarios.}
    All methods are trained on \texttt{navtrain} with CFN Aug data.}
    \label{tab:hugsim}
    \renewcommand{\arraystretch}{0.8}
    \resizebox{0.85\columnwidth}{!}{%
    \begin{tabular}{l|ccccc}
        \toprule
        & \multicolumn{5}{c}{HD-Score$\uparrow$} \\
        \cmidrule(l){2-6}
        Method & Easy & Medium & Hard & Extreme & Avg. \\
        \midrule[\heavyrulewidth]
        DiffusionDrive
        & 65.0 & 23.5 & 9.9 & 25.1 & 26.5 \\
        LTF
        & 67.1 & 30.4 & 13.2 & 26.4 & 30.3 \\
        DrivoR
        & 65.6 & 43.1 & 12.1 & 25.7 & 34.2 \\
        SafeDrive
        & 60.8 & 46.5 & 22.5 & 22.9 & 36.6 \\
        \midrule[0.1pt]
        \rowcolor{navidriverow}
        \textbf{NaviDrive (Ours)}
        & \textbf{74.9} & \textbf{49.4} & \textbf{23.3} & \textbf{27.0} & \textbf{40.9} \\
        \bottomrule
    \end{tabular}%
    }
    \vspace{-10pt}
\end{table}

\section{Counterfactual Navigation Augmentation}
\label{sec:cna}

\begin{figure}[t]
    \centering
    \includegraphics[width=1.0\columnwidth]{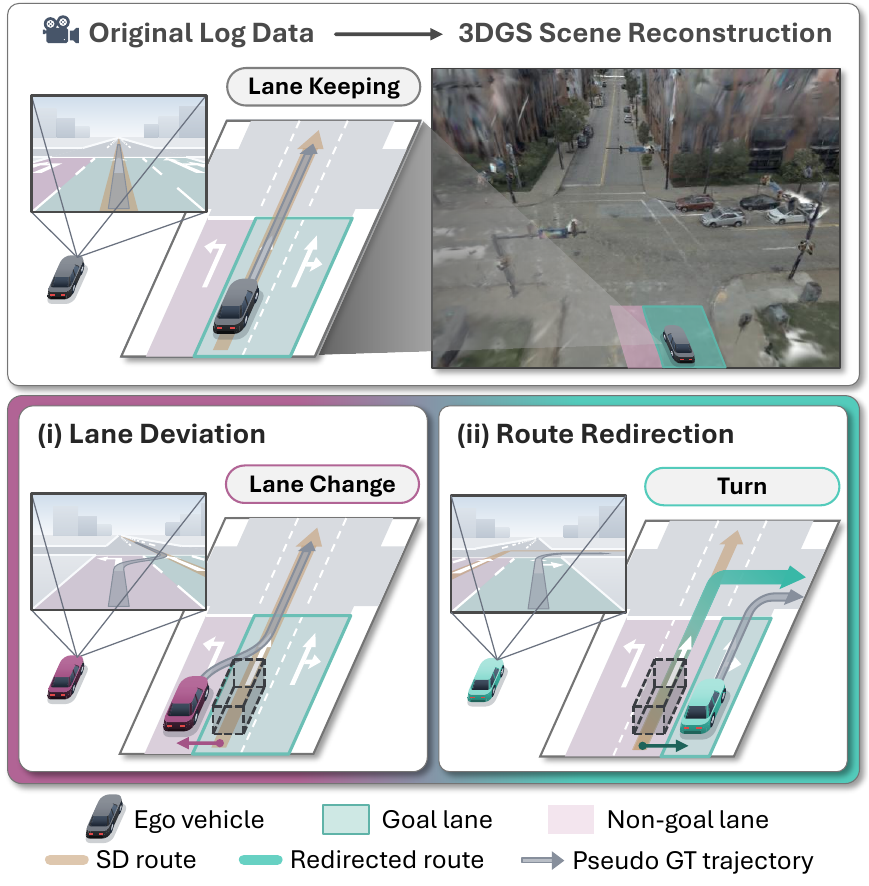}
    \caption{\textbf{Overview of the CFN augmentation pipeline.} Lane Deviation and Route Redirection create lane-change and turn scenarios with rendered images and pseudo-ground-truth trajectories.}
    \label{fig:CFN_Aug}
\end{figure}

Expert driving logs are heavily dominated by lane-keeping scenarios, while lane changes and turns are underrepresented (see Figure~\ref{fig:intro2}). 
To address this imbalance, we propose CFN Aug, which generates counterfactual scenarios grounded in the SD route.
The required navigation action depends on the relationship between the current ego lane and the SD route. We exploit this relationship to generate counterfactual scenarios that require lane changes or alternative turns.
As shown in Figure~\ref{fig:CFN_Aug}, we realize these scenarios by repositioning the ego vehicle within reconstructed 3DGS scenes and rendering camera images from the modified poses. Each scenario is then annotated with a navigation meta-action label and paired with an intent-conditioned pseudo-ground-truth trajectory.
These scenarios provide explicit supervision for lane-level navigation reasoning.
\vspace{20pt}

\paragraph{Counterfactual Scenario Generation.}

We construct counterfactual navigation scenarios using two operations: \textit{Lane Deviation} and \textit{Route Redirection}, which expand supervision for lane changes and turns, respectively.
When relocating the ego vehicle, we discard samples
in which the relocated vehicle overlaps surrounding agents.
Camera observations at the modified ego poses are rendered from reconstructed 3DGS scenes~\cite{mtgs,worldengine}.
Details are provided in the supplement.

\begin{itemize}
    \item \textbf{Lane Deviation.}
We define lanes compatible with the SD route as
\emph{goal lanes} and the remaining lanes as \emph{non-goal lanes}.
We shift the ego vehicle from its original \emph{goal lane} to a
\emph{non-goal lane} without changing the SD route.
Each scenario is then assigned a left or right lane-change
meta-action based on the relative position of the \emph{goal lane}.

    \item \textbf{Route Redirection.}
We change the SD route to specify an alternative left or right turn at an upcoming intersection.
If the current lane does not permit the new turn, we relocate the ego vehicle to the corresponding turn lane.
\end{itemize}

\paragraph{Intent-conditioned Trajectory Generation.} 

For each counterfactual scenario, we generate a pseudo-ground-truth trajectory toward a target point on the goal lane.
We position this point along the lane based on the logged ego progress, using PDM-Closed~\cite{pdm} to account for surrounding traffic.
To keep the trajectory realistic, we take the closest human driving trajectory that satisfies kinematic and safety constraints~\cite{navsim}. Details are provided in the supplement.

\section{Experiments}

\subsection{Training Dataset}
We train NaviDrive on NAVSIM~\cite{navsim,openscene,nuplan}, which provides real-world driving logs with 2\,Hz annotations, including ego states, HD maps, and bounding boxes.
We use the 85k \texttt{navtrain} samples from the training logs and extend them with 65k samples generated by CFN Aug.
All samples, both real and augmented, are paired with an SD route generated using Odyssey's pipeline~\cite{odyssey} and labeled with one of our five navigation meta-actions.
\begin{table}[tb]
    \centering
    \caption{\textbf{Open-loop planning performance on NAVSIM.} All methods are trained on \texttt{navtrain} with CFN Aug data.}
    \label{tab:epdms_comparison}
    \scriptsize
    \renewcommand{\arraystretch}{0.85}
    \setlength{\tabcolsep}{2pt}
    \begin{tabularx}{\columnwidth}{
        @{}l|
        *{7}{>{\centering\arraybackslash}X}|
        >{\centering\arraybackslash}p{0.12\columnwidth}@{}
    }
        \toprule
        Method & NC & DAC & DDC & EP
        & TTC & LK & EC & EPDMS$\uparrow$ \\
        \midrule[\heavyrulewidth]
        LTF
            & 97.7 & 95.8 & 99.6 & 87.6
            & 96.8 & 96.6 & 86.9 & 87.4 \\
        DiffusionDrive
            & 97.9 & 95.9 & 99.5 & 87.7
            & 97.1 & 96.5 & 87.1 & 87.7 \\
        SafeDrive
            & 98.6 & 98.1 & 99.3 & 87.0
            & 98.1 & 96.1 & 80.4 & 89.0 \\
        DrivoR
            & 98.9 & \textbf{98.8} & 98.8 & \textbf{92.3}
            & 98.3 & 94.9 & 78.9 & 90.5 \\
        \midrule[0.1pt]
        \rowcolor{navidriverow}
        \textbf{NaviDrive (Ours)}
            & \textbf{99.3} & 98.7 & \textbf{99.8} & 85.0
            & \textbf{98.7} & \textbf{97.0} & \textbf{87.3} & \textbf{90.8} \\
        \bottomrule
    \end{tabularx}
    \vspace{-10pt}
\end{table}

\subsection{Benchmarks \& Metrics}
\paragraph{Odyssey.}
Odyssey~\cite{odyssey} provides 100 long-horizon closed-loop scenarios from nuPlan with SD-route guidance.
RouteDS multiplies route completion (RC) by navigation and safety penalty factors.
SD-route Compliance (SDC) is the percentage of rollouts entirely on the SD route.
Pre-Lane Change Accuracy (PLCA) and Score (PLCS) assess pre-turn lane positioning over reached intersections and all route intersections, respectively.
$P_{\mathrm{col}}$ and $P_{\mathrm{off}}$ are the collision and off-road penalty factors averaged over scenarios, where 1 indicates no penalty.
We report main results under both non-reactive and reactive traffic, and ablations under non-reactive traffic.

\paragraph{HUGSIM.}
We evaluate closed-loop driving on 217 photorealistic HUGSIM~\cite{hugsim} scenarios from the 345-scenario test set used in DrivoR~\cite{drivor}, excluding Waymo scenarios that lack GPS data required for SD routes.
We report the HUGSIM Driving Score (HD-Score), which scales route completion by NC, DAC, TTC, and COM.

\paragraph{NAVSIM.}
For open-loop evaluation, we report results on the \texttt{navtest} split (12k samples) of NAVSIM.
We report the Extended PDM Score (EPDMS), a closed-loop-derived metric that assesses safety (NC, DAC, and TTC), rule compliance (DDC and TLC), ego progress (EP), lane keeping (LK), and comfort (HC and EC).

\begin{table}[tb]
    \centering
    \caption{\textbf{Effect of main components.}}
    \label{tab:navidrive_ablation}
    \footnotesize
    \setlength{\tabcolsep}{2pt}
    \renewcommand{\arraystretch}{0.95}
    \begin{tabularx}{\columnwidth}{
        @{}l|
        >{\centering\arraybackslash}p{0.14\columnwidth}
        *{6}{>{\centering\arraybackslash}X}@{}
    }
        \toprule
        Configuration & RouteDS$\uparrow$ & RC & SDC & PLCA & PLCS
        & $P_{\mathrm{col}}$ & $P_{\mathrm{off}}$ \\
        \midrule[\heavyrulewidth]
        Baseline           & 48.4 & 96.9 & 99  & 76.5 & 73.8 & 0.63 & 0.89 \\
        \midrule[0.1pt]
        + CFN Aug          & 62.9 & 98.2 & 99  & 92.3 & 90.7 & 0.71 & 0.95 \\
        + Meta-action      & 58.8 & \textbf{98.9} & \textbf{100} & 92.4 & 91.9 & 0.66 & 0.96 \\
        + Expert           & 69.1 & 97.1 & \textbf{100} & 92.2 & 89.0 & 0.78 & 0.96 \\
        + Fallback         & 72.5 & 97.8 & 99  & 94.6 & 92.4 & 0.80 & 0.96 \\
        \rowcolor{navidriverow}
        + Safety Guardrail & \textbf{74.4} & 98.8 & \textbf{100} & \textbf{94.7} & \textbf{93.0} & \textbf{0.81} & \textbf{0.97} \\
        \bottomrule
    \end{tabularx}
\end{table}

\begin{table}[tb]
    \centering
    \caption{\textbf{Effect of explicit lane-level navigation reasoning.}}
    \label{tab:intent_ablation}
    \renewcommand{\arraystretch}{0.85}
    \footnotesize
    \setlength{\tabcolsep}{2pt}
    \resizebox{\columnwidth}{!}{%
    \begin{tabular}{@{}ll*{7}{c}@{}}
        \toprule
        Input & Variant
        & RouteDS$\uparrow$
        & RC
        & SDC
        & PLCA
        & PLCS
        & $P_{\mathrm{col}}$
        & $P_{\mathrm{off}}$ \\
        \midrule[\heavyrulewidth]

        Driving cmd. & Command-guided
        & 55.3 & 83.1 & 76 & 93.5 & 79.4 & 0.81 & 0.95 \\

        \midrule

        \multirow{3}{*}{SD route}
        & Learnable
        & 67.3 & 95.6 & 94 & 90.6 & 86.3 & 0.80 & 0.95 \\

        & Meta-action-3
        & 71.2 & 92.8 & 99 & 92.9 & 88.1
        & \textbf{0.84} & \textbf{0.97} \\

        & \cellcolor{navidriverow}\textbf{Meta-action-5} \textit{(Ours)}
        & \cellcolor{navidriverow}\textbf{74.4}
        & \cellcolor{navidriverow}\textbf{98.8}
        & \cellcolor{navidriverow}\textbf{100}
        & \cellcolor{navidriverow}\textbf{94.7}
        & \cellcolor{navidriverow}\textbf{93.0}
        & \cellcolor{navidriverow}0.81
        & \cellcolor{navidriverow}\textbf{0.97} \\
        \bottomrule
    \end{tabular}%
    }
\end{table}

\begin{table}[tb]
    \centering
    \caption{\textbf{Effect of expert separation.} \textit{None} shares one decoder across all meta-actions. Latency is measured on one B200 GPU.}
    \label{tab:expert_ablation}
    \renewcommand{\arraystretch}{0.85}
    \footnotesize
    \setlength{\tabcolsep}{2pt}
    \resizebox{\columnwidth}{!}{%
    \begin{tabular}{@{}l|*{7}{c}|c@{}}
        \toprule
        Separation
        & RouteDS$\uparrow$ & RC & SDC & PLCA & PLCS
        & $P_{\mathrm{col}}$ & $P_{\mathrm{off}}$ & \begin{tabular}[c]{@{}c@{}}Latency\\(ms)$\downarrow$\end{tabular} \\
        \midrule[\heavyrulewidth]
        None
        & 66.2 & 97.9 & 99 & 92.3 & 90.7 & 0.75 & 0.96 & \textbf{73.4} \\
        \midrule[0.1pt]
        Head
        & 72.7 & 98.7 & 99 & 93.0 & 92.4 & \textbf{0.81} & \textbf{0.97} & 74.8 \\
        Head + FFN
        & 66.2 & 95.3 & 97 & 92.0 & 89.8 & 0.77 & 0.96 & 75.8 \\
        \rowcolor{navidriverow}
        Decoder (Ours)
        & \textbf{74.4} & \textbf{98.8} & \textbf{100} & \textbf{94.7} & \textbf{93.0} & \textbf{0.81} & \textbf{0.97} & 75.7 \\
        \bottomrule
    \end{tabular}%
    }
\end{table}

\subsection{Implementation Details}
NaviDrive uses a pretrained DINOv3~\cite{dinov3} ViT-S backbone to encode three $480 \times 270$ camera views per frame and incorporates two past frames sampled at 0.5\,s intervals for temporal fusion.
The IntentExpert planning decoder uses 256 anchors obtained by $k$-means clustering of \texttt{navtrain} trajectories.
Both IntentGuide and the IntentExpert planning decoder use two transformer layers.
The fallback confidence threshold $\tau$ and normalization constant $Z$ are set to 0.7 and 1.2, respectively.
We train the model end-to-end for 15 epochs on 8 NVIDIA B200 GPUs using AdamW, with a batch size of 8 per GPU and an initial learning rate of $1.4 \times 10^{-4}$.
For a fair comparison, all baselines are retrained to use the same SD-route inputs and camera-only observations, following Odyssey~\cite{odyssey}.

\subsection{Main Results}

\paragraph{Results on Odyssey.}
As shown in Table~\ref{tab:odyssey_comparison}, NaviDrive substantially outperforms all compared methods, achieving the highest RouteDS under both non-reactive and reactive traffic.
Under non-reactive traffic, NaviDrive achieves a RouteDS of 74.4, surpassing the previous best, SafeDrive$^{*}$, by 20.0 points.
NaviDrive also delivers strong lane-level route-following performance, with PLCA and PLCS reaching 94.7 and 93.0, exceeding DiffusionDrive by 12.7 and 12.5 points, respectively.
These results show that NaviDrive effectively translates road-level route guidance into lane-level navigation decisions, enabling timely preparation for upcoming turns during long-horizon driving.

\paragraph{Results on HUGSIM and NAVSIM.}
On HUGSIM, NaviDrive demonstrates its ability to handle diverse adversarial dynamic scenarios, achieving the highest average HD-Score of 40.9 and ranking first at every difficulty level (Table~\ref{tab:hugsim}).
NaviDrive also achieves the highest EPDMS of 90.8 in open-loop evaluation on NAVSIM (Table~\ref{tab:epdms_comparison}).

\definecolor{navidriverow}{RGB}{232,246,243}
\providecommand{\cfncell}{\cellcolor{navidriverow}}

\newsavebox{\augtablebox}

\begin{table}[tb]
    \centering
    \caption{\textbf{Comparison of augmentation methods across planners.}
    Each augmentation adds 65k samples to \texttt{navtrain}. SafeDrive$^{*}$ selects by imitation score after safety filtering.}
    \label{tab:augmentation_comparison}
    \footnotesize
    \setlength{\tabcolsep}{2pt}
    \renewcommand{\arraystretch}{0.8}

    \newcommand{\augtablebody}{%
        \toprule
        Method & Aug.
        & RouteDS$\uparrow$ & SDC
        & PLCA & PLCS
        & $P_{\mathrm{col}}$ & $P_{\mathrm{off}}$ \\
        \midrule[\heavyrulewidth]
        \multirow{3}{*}{DrivoR}
            & --
            & 36.5 & 90 & 72.8 & 66.0 & 0.65 & 0.86 \\
            & SimScale
            & 45.2 & 88 & 73.9 & 65.7 & \textbf{0.75} & 0.90 \\
            & \cfncell CFN Aug
            & \cfncell \textbf{47.7} & \cfncell \textbf{92}
            & \cfncell \textbf{77.0} & \cfncell \textbf{73.8}
            & \cfncell 0.73 & \cfncell \textbf{0.91} \\
        \midrule[0.1pt]
        \multirow{3}{*}{SafeDrive$^{*}$}
            & --
            & 54.4 & 96 & 76.7 & 72.7 & 0.74 & 0.90 \\
            & SimScale
            & 62.7 & 95 & 81.7 & 76.5 & \textbf{0.79} & \textbf{0.96} \\
            & \cfncell CFN Aug
            & \cfncell \textbf{64.5} & \cfncell \textbf{97}
            & \cfncell \textbf{90.6} & \cfncell \textbf{84.3}
            & \cfncell \textbf{0.79} & \cfncell \textbf{0.96} \\
        \midrule[0.1pt]
        \multirow{3}{*}{NaviDrive}
            & --
            & 55.9 & 96 & 76.6 & 67.7 & 0.82 & 0.91 \\
            & SimScale
            & 62.4 & 93 & 80.1 & 75.0 & \textbf{0.85} & 0.95 \\
            & \cfncell CFN Aug
            & \cfncell \textbf{74.4} & \cfncell \textbf{100}
            & \cfncell \textbf{94.7} & \cfncell \textbf{93.0}
            & \cfncell 0.81 & \cfncell \textbf{0.97} \\
        \bottomrule
    }

    \sbox{\augtablebox}{%
        \begin{tabular}{@{}l|c|cccccc@{}}
            \augtablebody
        \end{tabular}%
    }

    \setlength{\tabcolsep}{%
        \dimexpr 2pt + 0.1875\wd\augtablebox/14\relax
    }

    \resizebox{1.0\columnwidth}{!}{%
        \begin{tabular}{@{}l|c|cccccc@{}}
            \augtablebody
        \end{tabular}%
    }
\end{table}

\subsection{Ablation Studies}
\paragraph{Contribution of Main Components.}
Table~\ref{tab:navidrive_ablation} shows the contribution of each NaviDrive component.
The baseline is trained on \texttt{navtrain} with a single planning decoder, without IntentGuide or the Safety Guardrail.
CFN Aug significantly strengthens lane-level route following, improving PLCA and PLCS by 15.8 and 16.9 points, respectively.
IntentGuide alone does not improve RouteDS, but combining it with IntentExpert raises RouteDS from 62.9 to 69.1, showing the benefit of linking navigation reasoning to local planning.
The fallback mechanism yields a further gain of 3.4 RouteDS points, highlighting the importance of accounting for intent uncertainty in expert selection.
Finally, the Safety Guardrail improves both collision and off-road penalty factors, increasing the final RouteDS to 74.4.

\paragraph{Expert Selection Strategies.}
We investigate how to select the appropriate trajectory expert for effective route following (Table~\ref{tab:intent_ablation}).
The command-guided variant uses rule-based left/right/straight commands for expert selection without SD-route input or meta-action prediction.
Its low RouteDS of 55.3 and SDC of 76 indicate that coarse directional commands are insufficient for reliable route following.
To assess explicit navigation reasoning, the learnable variant trains IntentGuide to select the expert whose predicted trajectory is closest to the demonstration, without predicting meta-actions.
This reduces RouteDS from 74.4 to 67.3, suggesting that NaviDrive's gains stem from explicit navigation reasoning rather than increased model capacity alone.
Finally, we examine intent granularity by reducing the five meta-actions to three classes: left (turn or lane change), lane keeping, and right (turn or lane change).
Separating these behaviors into five meta-actions improves RouteDS from 71.2 to 74.4 and PLCS from 88.1 to 93.0.
This gain underscores the importance of fine-grained lane-level navigation reasoning.

\begin{figure}[tb]
    \centering
    \includegraphics[width=1.0\columnwidth,height=\textheight,keepaspectratio]{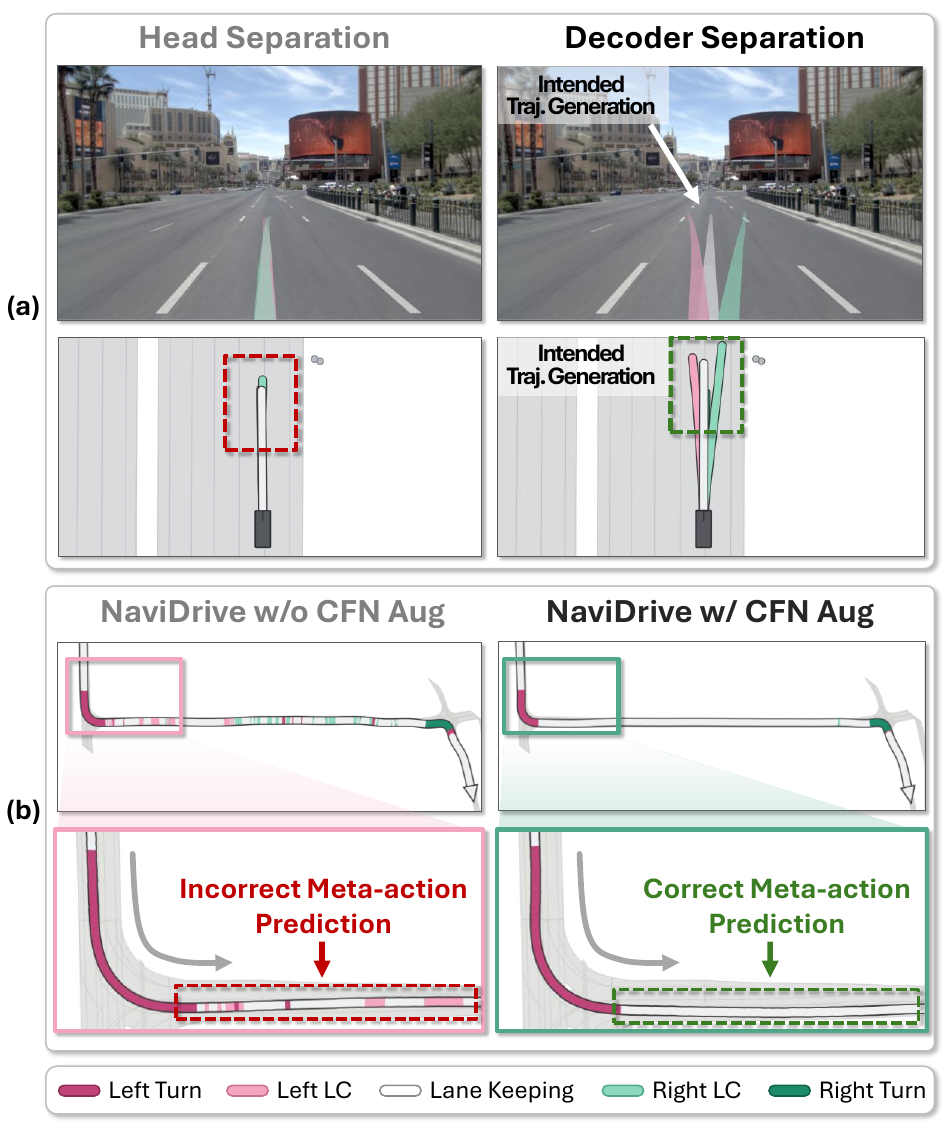}
    \caption{\textbf{Qualitative comparison of expert separation and CFN Aug.} (a) Visualization of predicted trajectories under head and decoder separation. (b) Comparison of meta-action predictions with and without CFN Aug.}
    \label{fig:pre_lane_change}
\end{figure}

\begin{figure}[tb]
    \centering
    \includegraphics[width=0.93\columnwidth]{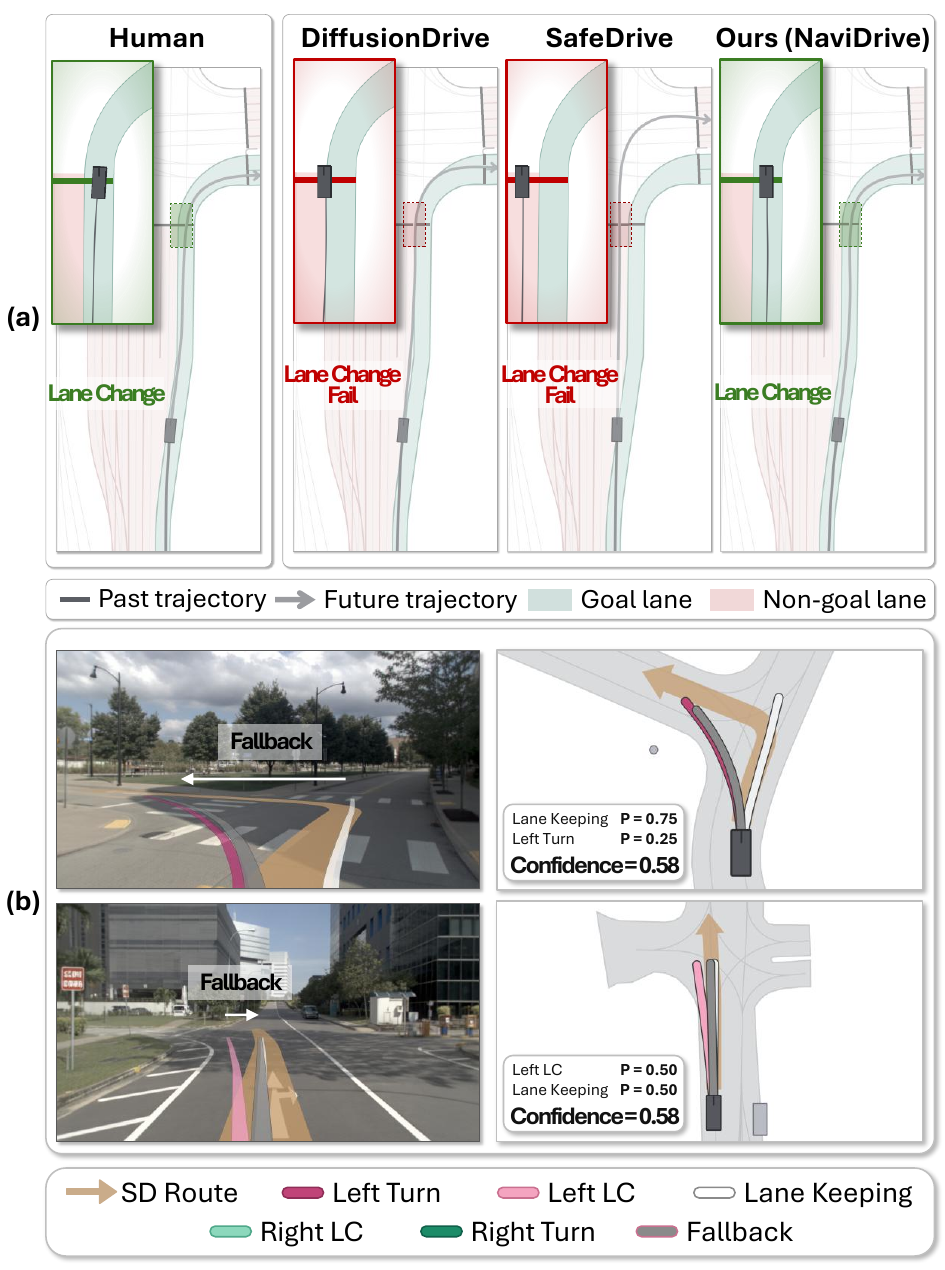}
    \caption{\textbf{Qualitative results of NaviDrive.} (a) Comparison of pre-lane-change behavior before an upcoming right turn across driving methods. (b) Visualization of generalist fallback under uncertain meta-action predictions.}
    \label{fig:meta_action_qualitative}
    \vspace{-10pt}
\end{figure}

\paragraph{Extent of Expert Separation.}
We investigate how much of the planning network should be separated into dedicated experts.
As shown in Table~\ref{tab:expert_ablation}, separating the full decoder raises RouteDS from 72.7 to 74.4 compared with separating only the planning heads, with a marginal increase in inference latency.
Figure~\ref{fig:pre_lane_change}(a) further shows that head-only separation produces overlapping trajectories across different meta-actions, suggesting that the shared decoder limits maneuver-specific feature learning.
Separating both heads and FFNs also fails to improve performance, underscoring the benefit of allowing each expert to learn its own decoding representations.

\paragraph{Augmentation across Planners.}
We test whether CFN Aug also improves navigation performance in planners other than NaviDrive and compare CFN Aug with SimScale~\cite{simscale} (Table~\ref{tab:augmentation_comparison}).
CFN Aug outperforms SimScale across the three planners, with the largest RouteDS margin of 12.0 points on NaviDrive, suggesting that NaviDrive's intent-guided architecture benefits particularly from the additional lane-change and turning demonstrations.
This benefit is also reflected in Figure~\ref{fig:pre_lane_change}(b), where CFN Aug stabilizes meta-action predictions along a straight road, reducing oscillations between lane keeping and lane changes.

\subsection{Qualitative Results}

Figure~\ref{fig:meta_action_qualitative}(a) shows a pre-lane change before a right turn: like the human driver, NaviDrive reasons that the turn requires the goal lane and changes lanes early, whereas DiffusionDrive and SafeDrive stay in a non-goal lane.
Figure~\ref{fig:meta_action_qualitative}(b) illustrates the effectiveness of the fallback mechanism, where low confidence under uncertain meta-action predictions triggers a switch to the generalist expert, allowing NaviDrive to follow the SD route where the most probable dedicated expert fails.

\section{Conclusion}
We presented NaviDrive, which closes the gap between road-level SD routes and the lane-level maneuvers they require.
Rather than leaving the lane-level decision implicit in trajectory imitation, NaviDrive explicitly reasons about navigation intent and delegates its execution to a dedicated trajectory expert.
Counterfactual Navigation Augmentation addresses the data imbalance by rendering lane changes and turns that are underrepresented in real-world driving logs.
As a result, NaviDrive achieves SOTA performance on Odyssey and NAVSIM, demonstrating enhanced navigation capabilities through explicit lane-level reasoning.
\section*{LLM Usage Statement}
We used LLM-based assistants (Claude and ChatGPT) for editing and grammar correction of the manuscript text, and for searching and summarizing related literature.
Figures~\ref{fig:intro1} and~\ref{fig:intro2} were created with Claude (Anthropic), and the authors verified their technical accuracy.
We also used Claude Code (Anthropic) as a coding assistant to implement and debug parts of the training and evaluation code, write experiment scripts, and run and monitor experiments; all methods and experiments were designed by the authors, who reviewed the code and verified the results.
All technical content, claims, and citations were written or verified by the authors against the original papers.

{
    \small
    \bibliographystyle{ieeenat_fullname}
    \bibliography{main}

\begin{thebibliography}{73}
\providecommand{\natexlab}[1]{#1}
\providecommand{\url}[1]{\texttt{#1}}
\expandafter\ifx\csname urlstyle\endcsname\relax
  \providecommand{\doi}[1]{doi: #1}\else
  \providecommand{\doi}{doi: \begingroup \urlstyle{rm}\Url}\fi

\bibitem[Amini et~al.(2019)Amini, Rosman, Karaman, and Rus]{amini2019variational}
Alexander Amini, Guy Rosman, Sertac Karaman, and Daniela Rus.
\newblock Variational end-to-end navigation and localization.
\newblock In \emph{IEEE International Conference on Robotics and Automation}, pages 8958--8964, 2019.

\bibitem[Caesar et~al.(2020)Caesar, Bankiti, Lang, Vora, Liong, Xu, Krishnan, Pan, Baldan, and Beijbom]{nuscenes}
Holger Caesar, Varun Bankiti, Alex~H. Lang, Sourabh Vora, Venice~Erin Liong, Qiang Xu, Anush Krishnan, Yu Pan, Giancarlo Baldan, and Oscar Beijbom.
\newblock {nuScenes}: A multimodal dataset for autonomous driving.
\newblock In \emph{Proceedings of the IEEE/CVF Conference on Computer Vision and Pattern Recognition}, pages 11621--11631, 2020.

\bibitem[Caesar et~al.(2021)Caesar, Kabzan, Tan, Fong, Wolff, Lang, Fletcher, Beijbom, and Omari]{nuplan}
Holger Caesar, Juraj Kabzan, Kok~Seang Tan, Whye~Kit Fong, Eric Wolff, Alex Lang, Luke Fletcher, Oscar Beijbom, and Sammy Omari.
\newblock {nuPlan}: A closed-loop {ML}-based planning benchmark for autonomous vehicles.
\newblock \emph{arXiv preprint arXiv:2106.11810}, 2021.

\bibitem[Cao et~al.(2025)Cao, Hallgarten, Li, Dauner, Gu, Wang, Miron, Aiello, Li, Gilitschenski, Ivanovic, Pavone, Geiger, and Chitta]{pseudosim}
Wei Cao, Marcel Hallgarten, Tianyu Li, Daniel Dauner, Xunjiang Gu, Caojun Wang, Yakov Miron, Marco Aiello, Hongyang Li, Igor Gilitschenski, Boris Ivanovic, Marco Pavone, Andreas Geiger, and Kashyap Chitta.
\newblock Pseudo-simulation for autonomous driving.
\newblock In \emph{Proceedings of The 9th Conference on Robot Learning}, pages 4709--4722. PMLR, 2025.

\bibitem[Chen et~al.(2024)Chen, Ye, Xu, Cao, and Chen]{ppad}
Zhili Chen, Maosheng Ye, Shuangjie Xu, Tongyi Cao, and Qifeng Chen.
\newblock {PPAD}: Iterative interactions of prediction and planning for end-to-end autonomous driving.
\newblock In \emph{Proceedings of the European Conference on Computer Vision}, pages 239--256, 2024.

\bibitem[Chitta et~al.(2023)Chitta, Prakash, Jaeger, Yu, Renz, and Geiger]{transfuser}
Kashyap Chitta, Aditya Prakash, Bernhard Jaeger, Zehao Yu, Katrin Renz, and Andreas Geiger.
\newblock {TransFuser}: Imitation with transformer-based sensor fusion for autonomous driving.
\newblock \emph{IEEE Transactions on Pattern Analysis and Machine Intelligence}, 45\penalty0 (11):\penalty0 12878--12895, 2023.

\bibitem[Choi et~al.(2023)Choi, Kim, Yun, and Choi]{rpred}
Sehwan Choi, Jungho Kim, Junyong Yun, and Jun~Won Choi.
\newblock {R-Pred}: Two-stage motion prediction via tube-query attention-based trajectory refinement.
\newblock In \emph{Proceedings of the IEEE/CVF International Conference on Computer Vision}, pages 8525--8535, 2023.

\bibitem[Cui et~al.(2025)Cui, Wang, Li, Xie, Zou, Deng, Luo, Lu, Zhu, and Dai]{drivemlm}
Erfei Cui, Wenhai Wang, Zhiqi Li, Jiangwei Xie, Haoming Zou, Hanming Deng, Gen Luo, Lewei Lu, Xizhou Zhu, and Jifeng Dai.
\newblock {DriveMLM}: Aligning multi-modal large language models with behavioral planning states for autonomous driving.
\newblock \emph{Visual Intelligence}, 3:\penalty0 22, 2025.

\bibitem[Dauner et~al.(2023)Dauner, Hallgarten, Geiger, and Chitta]{pdm}
Daniel Dauner, Marcel Hallgarten, Andreas Geiger, and Kashyap Chitta.
\newblock Parting with misconceptions about learning-based vehicle motion planning.
\newblock In \emph{Conference on Robot Learning}, pages 1268--1281. PMLR, 2023.

\bibitem[Dauner et~al.(2024)Dauner, Hallgarten, Li, Weng, Huang, Yang, Li, Gilitschenski, Ivanovic, Pavone, Geiger, and Chitta]{navsim}
Daniel Dauner, Marcel Hallgarten, Tianyu Li, Xinshuo Weng, Zhiyu Huang, Zetong Yang, Hongyang Li, Igor Gilitschenski, Boris Ivanovic, Marco Pavone, Andreas Geiger, and Kashyap Chitta.
\newblock {NAVSIM}: Data-driven non-reactive autonomous vehicle simulation and benchmarking.
\newblock In \emph{Advances in Neural Information Processing Systems}, pages 28706--28719, 2024.

\bibitem[Dosovitskiy et~al.(2017)Dosovitskiy, Ros, Codevilla, Lopez, and Koltun]{carla}
Alexey Dosovitskiy, German Ros, Felipe Codevilla, Antonio Lopez, and Vladlen Koltun.
\newblock {CARLA}: An open urban driving simulator.
\newblock In \emph{Conference on Robot Learning}, pages 1--16. PMLR, 2017.

\bibitem[Dosovitskiy et~al.(2021)Dosovitskiy, Beyer, Kolesnikov, Weissenborn, Zhai, Unterthiner, Dehghani, Minderer, Heigold, Gelly, Uszkoreit, and Houlsby]{vit}
Alexey Dosovitskiy, Lucas Beyer, Alexander Kolesnikov, Dirk Weissenborn, Xiaohua Zhai, Thomas Unterthiner, Mostafa Dehghani, Matthias Minderer, Georg Heigold, Sylvain Gelly, Jakob Uszkoreit, and Neil Houlsby.
\newblock An image is worth 16x16 words: Transformers for image recognition at scale.
\newblock In \emph{International Conference on Learning Representations}, 2021.

\bibitem[Feng et~al.(2026{\natexlab{a}})Feng, Gao, Zablocki, Li, Li, Liu, Cord, and Alahi]{rap}
Lan Feng, Yang Gao, {\'E}loi Zablocki, Quanyi Li, Wuyang Li, Sichao Liu, Matthieu Cord, and Alexandre Alahi.
\newblock {RAP}: {3D} rasterization augmented end-to-end planning.
\newblock In \emph{International Conference on Learning Representations}, pages 37722--37737, 2026{\natexlab{a}}.

\bibitem[Feng et~al.(2026{\natexlab{b}})Feng, Xi, Chu, Wang, Deng, Wang, Lu, Wang, and Huang]{artemis}
Renju Feng, Ning Xi, Duanfeng Chu, Rukang Wang, Zejian Deng, Anzheng Wang, Liping Lu, Jinxiang Wang, and Yanjun Huang.
\newblock {ARTEMIS}: Autoregressive end-to-end trajectory planning with mixture of experts for autonomous driving.
\newblock \emph{IEEE Robotics and Automation Letters}, 11\penalty0 (1):\penalty0 226--233, 2026{\natexlab{b}}.

\bibitem[Guo et~al.(2026)Guo, Liu, Wu, Pan, and Lv]{ipad}
Ke Guo, Haochen Liu, Xiaojun Wu, Jia Pan, and Chen Lv.
\newblock {iPad}: Iterative proposal-centric end-to-end autonomous driving.
\newblock \emph{IEEE Robotics and Automation Letters}, 11\penalty0 (10):\penalty0 11142--11149, 2026.

\bibitem[Harley et~al.(2023)Harley, Fang, Li, Ambrus, and Fragkiadaki]{simplebev}
Adam~W. Harley, Zhaoyuan Fang, Jie Li, Rares Ambrus, and Katerina Fragkiadaki.
\newblock {Simple-BEV}: What really matters for multi-sensor {BEV} perception?
\newblock In \emph{IEEE International Conference on Robotics and Automation}, pages 2759--2765, 2023.

\bibitem[Hecker et~al.(2018)Hecker, Dai, and Van~Gool]{drive360}
Simon Hecker, Dengxin Dai, and Luc Van~Gool.
\newblock End-to-end learning of driving models with surround-view cameras and route planners.
\newblock In \emph{Proceedings of the European Conference on Computer Vision}, pages 449--468, 2018.

\bibitem[Hendrycks and Gimpel(2017)]{hendrycks2017baseline}
Dan Hendrycks and Kevin Gimpel.
\newblock A baseline for detecting misclassified and out-of-distribution examples in neural networks.
\newblock In \emph{International Conference on Learning Representations (ICLR)}, 2017.

\bibitem[Hu et~al.(2023)Hu, Yang, Chen, Li, Sima, Zhu, Chai, Du, Lin, Wang, Lu, Jia, Liu, Dai, Qiao, and Li]{uniad}
Yihan Hu, Jiazhi Yang, Li Chen, Keyu Li, Chonghao Sima, Xizhou Zhu, Siqi Chai, Senyao Du, Tianwei Lin, Wenhai Wang, Lewei Lu, Xiaosong Jia, Qiang Liu, Jifeng Dai, Yu Qiao, and Hongyang Li.
\newblock Planning-oriented autonomous driving.
\newblock In \emph{Proceedings of the IEEE/CVF Conference on Computer Vision and Pattern Recognition}, pages 17853--17862, 2023.

\bibitem[Hua et~al.(2026)Hua, Wang, Li, Jin, Zhang, Sheng, Chen, Gan, and Ding]{sngvla}
Zhihua Hua, Junli Wang, Pengfei Li, Qihao Jin, Bo Zhang, Kehua Sheng, Yilun Chen, Zhongxue Gan, and Wenchao Ding.
\newblock Unveiling the surprising efficacy of navigation understanding in end-to-end autonomous driving.
\newblock In \emph{IEEE International Conference on Robotics and Automation}, pages 10227--10234, 2026.

\bibitem[Jaeger et~al.(2023)Jaeger, Chitta, and Geiger]{hiddenbiases}
Bernhard Jaeger, Kashyap Chitta, and Andreas Geiger.
\newblock Hidden biases of end-to-end driving models.
\newblock In \emph{Proceedings of the IEEE/CVF International Conference on Computer Vision}, pages 8240--8249, 2023.

\bibitem[Jia et~al.(2024)Jia, Yang, Li, Zhang, and Yan]{bench2drive}
Xiaosong Jia, Zhenjie Yang, Qifeng Li, Zhiyuan Zhang, and Junchi Yan.
\newblock {Bench2Drive}: Towards multi-ability benchmarking of closed-loop end-to-end autonomous driving.
\newblock In \emph{Advances in Neural Information Processing Systems}, pages 819--844, 2024.

\bibitem[Jia et~al.(2025)Jia, You, Zhang, and Yan]{drivetransformer}
Xiaosong Jia, Junqi You, Zhiyuan Zhang, and Junchi Yan.
\newblock {DriveTransformer}: Unified transformer for scalable end-to-end autonomous driving.
\newblock In \emph{International Conference on Learning Representations}, pages 67227--67243, 2025.

\bibitem[Jiang et~al.(2023)Jiang, Chen, Xu, Liao, Chen, Zhou, Zhang, Liu, Huang, and Wang]{vad}
Bo Jiang, Shaoyu Chen, Qing Xu, Bencheng Liao, Jiajie Chen, Helong Zhou, Qian Zhang, Wenyu Liu, Chang Huang, and Xinggang Wang.
\newblock {VAD}: Vectorized scene representation for efficient autonomous driving.
\newblock In \emph{Proceedings of the IEEE/CVF International Conference on Computer Vision}, pages 8340--8350, 2023.

\bibitem[Jiang et~al.(2026)Jiang, Chen, Liao, Zhang, Yin, Zhang, Huang, Liu, and Wang]{senna}
Bo Jiang, Shaoyu Chen, Bencheng Liao, Xingyu Zhang, Wei Yin, Qian Zhang, Chang Huang, Wenyu Liu, and Xinggang Wang.
\newblock {Senna}: Bridging large vision-language models and end-to-end autonomous driving.
\newblock \emph{International Journal of Computer Vision}, 134:\penalty0 407, 2026.

\bibitem[Kerbl et~al.(2023)Kerbl, Kopanas, Leimk{\"u}hler, and Drettakis]{gaussiansplatting}
Bernhard Kerbl, Georgios Kopanas, Thomas Leimk{\"u}hler, and George Drettakis.
\newblock {3D} {Gaussian} splatting for real-time radiance field rendering.
\newblock \emph{ACM Transactions on Graphics}, 42\penalty0 (4):\penalty0 139:1--139:14, 2023.

\bibitem[Kim et~al.(2026{\natexlab{a}})Kim, Oh, Yu, Shin, Kwak, and Choi]{safedrive}
Jungho Kim, Jiyong Oh, Seunghoon Yu, Hongjae Shin, Donghyuk Kwak, and Jun~Won Choi.
\newblock {SafeDrive}: Fine-grained safety reasoning for end-to-end driving in a sparse world.
\newblock In \emph{Proceedings of the IEEE/CVF Conference on Computer Vision and Pattern Recognition}, pages 24854--24864, 2026{\natexlab{a}}.

\bibitem[Kim et~al.(2026{\natexlab{b}})Kim, Shin, Yu, Yoo, Kim, Oh, Kwak, Nam, Oh, Kim, Cho, Park, Seo, and Choi]{odyssey}
Jungho Kim, Hongjae Shin, Seunghoon Yu, Heecheol Yoo, Myeongjun Kim, Jiyong Oh, Donghyuk Kwak, Seunghyeop Nam, Haesung Oh, Hyunju Kim, Hyungchan Cho, Jaehyun Park, Soo~Won Seo, and Jun~Won Choi.
\newblock {Odyssey}: A closed-loop benchmark for long-horizon real-world driving with explicit navigation routes.
\newblock \emph{arXiv preprint arXiv:2610.06469}, 2026{\natexlab{b}}.

\bibitem[Kirby et~al.(2026)Kirby, Boulch, Xu, Yin, Puy, Zablocki, Bursuc, Gidaris, Marlet, Bartoccioni, Cao, Samet, Vu, and Cord]{drivor}
Ellington Kirby, Alexandre Boulch, Yihong Xu, Yuan Yin, Gilles Puy, {\'E}loi Zablocki, Andrei Bursuc, Spyros Gidaris, Renaud Marlet, Florent Bartoccioni, Anh-Quan Cao, Nermin Samet, Tuan-Hung Vu, and Matthieu Cord.
\newblock Driving on registers.
\newblock In \emph{Proceedings of the IEEE/CVF Conference on Computer Vision and Pattern Recognition}, pages 32058--32069, 2026.

\bibitem[Lakshminarayanan et~al.(2017)Lakshminarayanan, Pritzel, and Blundell]{lakshminarayanan2017simple}
Balaji Lakshminarayanan, Alexander Pritzel, and Charles Blundell.
\newblock Simple and scalable predictive uncertainty estimation using deep ensembles.
\newblock In \emph{Advances in Neural Information Processing Systems (NeurIPS)}, 2017.

\bibitem[Li et~al.(2025{\natexlab{a}})Li, Qiu, Wu, Lindstr{\"o}m, Su, Nie{\ss}ner, and Li]{mtgs}
Tianyu Li, Yihang Qiu, Zhenhua Wu, Carl Lindstr{\"o}m, Peng Su, Matthias Nie{\ss}ner, and Hongyang Li.
\newblock {MTGS}: Multi-traversal {Gaussian} splatting.
\newblock \emph{arXiv preprint arXiv:2503.12552}, 2025{\natexlab{a}}.

\bibitem[Li et~al.(2026{\natexlab{a}})Li, Chen, Wang, Liu, Chitta, Yang, Lu, Ye, Qiu, Wang, Zou, Peng, Pan, Su, Bursuc, Li, Geiger, Su, and Li]{worldengine}
Tianyu Li, Li Chen, Caojun Wang, Haochen Liu, Kashyap Chitta, Zhenjie Yang, Yuhang Lu, Naisheng Ye, Yihang Qiu, Yufei Wang, Luoxi Zou, Jiaxin Peng, Jin Pan, Zhaoyu Su, Andrei Bursuc, Shengbo~Eben Li, Andreas Geiger, Peng Su, and Hongyang Li.
\newblock {World Engine}: Towards the era of post-training for autonomous driving.
\newblock \emph{arXiv preprint arXiv:2606.19836}, 2026{\natexlab{a}}.

\bibitem[Li et~al.(2022{\natexlab{a}})Li, Mao, Girshick, and He]{vitdet}
Yanghao Li, Hanzi Mao, Ross Girshick, and Kaiming He.
\newblock Exploring plain vision transformer backbones for object detection.
\newblock In \emph{European Conference on Computer Vision}, pages 280--296, 2022{\natexlab{a}}.

\bibitem[Li et~al.(2025{\natexlab{b}})Li, Wang, Liu, He, Fan, and Zhang]{wote}
Yingyan Li, Yuqi Wang, Yang Liu, Jiawei He, Lue Fan, and Zhaoxiang Zhang.
\newblock End-to-end driving with online trajectory evaluation via {BEV} world model.
\newblock In \emph{Proceedings of the IEEE/CVF International Conference on Computer Vision}, pages 27137--27146, 2025{\natexlab{b}}.

\bibitem[Li et~al.(2026{\natexlab{b}})Li, Xiong, Guo, Li, Yan, Xu, Zhou, Chen, Sun, Wang, Ma, Chen, Ye, Liu, and Wang]{recogdrive}
Yongkang Li, Kaixin Xiong, Xiangyu Guo, Fang Li, Sixu Yan, Gangwei Xu, Lijun Zhou, Long Chen, Haiyang Sun, Bing Wang, Kun Ma, Guang Chen, Hangjun Ye, Wenyu Liu, and Xinggang Wang.
\newblock {ReCogDrive}: A reinforced cognitive framework for end-to-end autonomous driving.
\newblock In \emph{International Conference on Learning Representations}, pages 157518--157556, 2026{\natexlab{b}}.

\bibitem[Li et~al.(2022{\natexlab{b}})Li, Wang, Li, Xie, Sima, Lu, Qiao, and Dai]{bevformer}
Zhiqi Li, Wenhai Wang, Hongyang Li, Enze Xie, Chonghao Sima, Tong Lu, Yu Qiao, and Jifeng Dai.
\newblock {BEVFormer}: Learning bird's-eye-view representation from multi-camera images via spatiotemporal transformers.
\newblock In \emph{Proceedings of the European Conference on Computer Vision}, pages 1--18, 2022{\natexlab{b}}.

\bibitem[Li et~al.(2024)Li, Li, Wang, Lan, Yu, Ji, Li, Zhu, Kautz, Wu, Jiang, and Alvarez]{hydramdp}
Zhenxin Li, Kailin Li, Shihao Wang, Shiyi Lan, Zhiding Yu, Yishen Ji, Zhiqi Li, Ziyue Zhu, Jan Kautz, Zuxuan Wu, Yu-Gang Jiang, and Jose~M. Alvarez.
\newblock {Hydra-MDP}: End-to-end multimodal planning with multi-target {Hydra-Distillation}.
\newblock \emph{arXiv preprint arXiv:2406.06978}, 2024.

\bibitem[Li et~al.(2025{\natexlab{c}})Li, Yao, Wang, Sun, Chen, Chang, Shen, Wu, Lan, and Alvarez]{gtrs}
Zhenxin Li, Wenhao Yao, Zi Wang, Xinglong Sun, Joshua Chen, Nadine Chang, Maying Shen, Zuxuan Wu, Shiyi Lan, and Jose~M. Alvarez.
\newblock Generalized trajectory scoring for end-to-end multimodal planning.
\newblock \emph{arXiv preprint arXiv:2506.06664}, 2025{\natexlab{c}}.

\bibitem[Liao et~al.(2025)Liao, Chen, Yin, Jiang, Wang, Yan, Zhang, Li, Zhang, Zhang, and Wang]{diffusiondrive}
Bencheng Liao, Shaoyu Chen, Haoran Yin, Bo Jiang, Cheng Wang, Sixu Yan, Xinbang Zhang, Xiangyu Li, Ying Zhang, Qian Zhang, and Xinggang Wang.
\newblock {DiffusionDrive}: Truncated diffusion model for end-to-end autonomous driving.
\newblock In \emph{Proceedings of the IEEE/CVF Conference on Computer Vision and Pattern Recognition}, pages 12037--12047, 2025.

\bibitem[Lin et~al.(2017)Lin, Goyal, Girshick, He, and Doll{\'a}r]{focalloss}
Tsung-Yi Lin, Priya Goyal, Ross Girshick, Kaiming He, and Piotr Doll{\'a}r.
\newblock Focal loss for dense object detection.
\newblock In \emph{Proceedings of the IEEE/CVF International Conference on Computer Vision}, pages 2980--2988, 2017.

\bibitem[Newson and Krumm(2009)]{newson2009hidden}
Paul Newson and John Krumm.
\newblock Hidden {Markov} map matching through noise and sparseness.
\newblock In \emph{Proceedings of the 17th ACM SIGSPATIAL International Conference on Advances in Geographic Information Systems}, pages 336--343, 2009.

\bibitem[Ni et~al.(2026)Ni, Zhao, Wang, Zhu, Qin, Chen, Jia, Huang, and Mei]{recondreamerrl}
Chaojun Ni, Guosheng Zhao, Xiaofeng Wang, Zheng Zhu, Wenkang Qin, Xinze Chen, Guanghong Jia, Guan Huang, and Wenjun Mei.
\newblock {ReconDreamer-RL}: Enhancing reinforcement learning via diffusion-based reconstruction.
\newblock In \emph{Proceedings of the European Conference on Computer Vision}, 2026.

\bibitem[Ohn-Bar et~al.(2020)Ohn-Bar, Prakash, Behl, Chitta, and Geiger]{situational}
Eshed Ohn-Bar, Aditya Prakash, Aseem Behl, Kashyap Chitta, and Andreas Geiger.
\newblock Learning situational driving.
\newblock In \emph{Proceedings of the IEEE/CVF Conference on Computer Vision and Pattern Recognition}, pages 11293--11302, 2020.

\bibitem[{OpenScene Contributors}(2023)]{openscene}
{OpenScene Contributors}.
\newblock {OpenScene}: The largest up-to-date {3D} occupancy prediction benchmark in autonomous driving.
\newblock \url{https://github.com/OpenDriveLab/OpenScene}, 2023.

\bibitem[Ort et~al.(2020)Ort, Murthy, Banerjee, Gottipati, Bhatt, Gilitschenski, Paull, and Rus]{maplite}
Teddy Ort, Krishna Murthy, Rohan Banerjee, Sai~Krishna Gottipati, Dhaivat Bhatt, Igor Gilitschenski, Liam Paull, and Daniela Rus.
\newblock {MapLite}: Autonomous intersection navigation without a detailed prior map.
\newblock \emph{IEEE Robotics and Automation Letters}, 5\penalty0 (2):\penalty0 556--563, 2020.

\bibitem[Peng et~al.(2025)Peng, Bai, Zhang, Xu, Liu, Zheng, Chen, and Lu]{navigscene}
Qucheng Peng, Chen Bai, Guoxiang Zhang, Bo Xu, Xiaotong Liu, Xiaoyin Zheng, Chen Chen, and Cheng Lu.
\newblock {NavigScene}: Bridging local perception and global navigation for beyond-visual-range autonomous driving.
\newblock In \emph{Proceedings of the ACM International Conference on Multimedia}, pages 4193--4202, 2025.

\bibitem[Shi et~al.(2022)Shi, Jiang, Dai, and Schiele]{mtr}
Shaoshuai Shi, Li Jiang, Dengxin Dai, and Bernt Schiele.
\newblock Motion transformer with global intention localization and local movement refinement.
\newblock In \emph{Advances in Neural Information Processing Systems}, pages 6531--6543, 2022.

\bibitem[Sima et~al.(2024)Sima, Renz, Chitta, Chen, Zhang, Xie, Bei{\ss}wenger, Luo, Geiger, and Li]{drivelm}
Chonghao Sima, Katrin Renz, Kashyap Chitta, Li Chen, Hanxue Zhang, Chengen Xie, Jens Bei{\ss}wenger, Ping Luo, Andreas Geiger, and Hongyang Li.
\newblock {DriveLM}: Driving with graph visual question answering.
\newblock In \emph{Proceedings of the European Conference on Computer Vision}, 2024.

\bibitem[Sim{\'e}oni et~al.(2025)Sim{\'e}oni, Vo, Seitzer, Baldassarre, Oquab, Jose, Khalidov, Szafraniec, Yi, Ramamonjisoa, Massa, Haziza, Wehrstedt, Wang, Darcet, Moutakanni, Sentana, Roberts, Vedaldi, Tolan, Brandt, Couprie, Mairal, J{\'e}gou, Labatut, and Bojanowski]{dinov3}
Oriane Sim{\'e}oni, Huy~V. Vo, Maximilian Seitzer, Federico Baldassarre, Maxime Oquab, Cijo Jose, Vasil Khalidov, Marc Szafraniec, Seungeun Yi, Micha{\"e}l Ramamonjisoa, Francisco Massa, Daniel Haziza, Luca Wehrstedt, Jianyuan Wang, Timoth{\'e}e Darcet, Th{\'e}o Moutakanni, Leonel Sentana, Claire Roberts, Andrea Vedaldi, Jamie Tolan, John Brandt, Camille Couprie, Julien Mairal, Herv{\'e} J{\'e}gou, Patrick Labatut, and Piotr Bojanowski.
\newblock {DINOv3}.
\newblock \emph{arXiv preprint arXiv:2508.10104}, 2025.

\bibitem[Sun et~al.(2020)Sun, Kretzschmar, Dotiwalla, Chouard, Patnaik, Tsui, Guo, Zhou, Chai, Caine, Vasudevan, Han, Ngiam, Zhao, Timofeev, Ettinger, Krivokon, Gao, Joshi, Zhang, Shlens, Chen, and Anguelov]{waymo}
Pei Sun, Henrik Kretzschmar, Xerxes Dotiwalla, Aurelien Chouard, Vijaysai Patnaik, Paul Tsui, James Guo, Yin Zhou, Yuning Chai, Benjamin Caine, Vijay Vasudevan, Wei Han, Jiquan Ngiam, Hang Zhao, Aleksei Timofeev, Scott Ettinger, Maxim Krivokon, Amy Gao, Aditya Joshi, Yu Zhang, Jonathon Shlens, Zhifeng Chen, and Dragomir Anguelov.
\newblock Scalability in perception for autonomous driving: {Waymo Open Dataset}.
\newblock In \emph{Proceedings of the IEEE/CVF Conference on Computer Vision and Pattern Recognition}, pages 2446--2454, 2020.

\bibitem[Sun et~al.(2025)Sun, Lin, Shi, Zhang, Wu, and Zheng]{sparsedrive}
Wenchao Sun, Xuewu Lin, Yining Shi, Chuang Zhang, Haoran Wu, and Sifa Zheng.
\newblock {SparseDrive}: End-to-end autonomous driving via sparse scene representation.
\newblock In \emph{IEEE International Conference on Robotics and Automation}, pages 8795--8801, 2025.

\bibitem[Tian et~al.(2026)Tian, Li, Liu, Yang, Qiu, Li, Wang, Gao, Zhang, Wang, Ye, Chen, and Li]{simscale}
Haochen Tian, Tianyu Li, Haochen Liu, Jiazhi Yang, Yihang Qiu, Guang Li, Junli Wang, Yinfeng Gao, Zhang Zhang, Liang Wang, Hangjun Ye, Long Chen, and Hongyang Li.
\newblock {SimScale}: Learning to drive via real-world simulation at scale.
\newblock In \emph{Proceedings of the IEEE/CVF Conference on Computer Vision and Pattern Recognition}, pages 36365--36374, 2026.

\bibitem[Tian et~al.(2024)Tian, Gu, Li, Liu, Wang, Zhao, Zhan, Jia, Lang, and Zhao]{drivevlm}
Xiaoyu Tian, Junru Gu, Bailin Li, Yicheng Liu, Yang Wang, Zhiyong Zhao, Kun Zhan, Peng Jia, Xianpeng Lang, and Hang Zhao.
\newblock {DriveVLM}: The convergence of autonomous driving and large vision-language models.
\newblock In \emph{Conference on Robot Learning}, pages 4698--4726. PMLR, 2024.

\bibitem[{TypeSafe}(2026)]{jev_confidence}
{TypeSafe}.
\newblock Jev: Confidence.
\newblock \url{https://docs.typesafe.ai/confidence}, 2026.
\newblock Accessed: 2026-11-11.

\bibitem[Voloshyn et~al.(2026)Voloshyn, Martens, Liu, Vink{\aa}s, and Fu]{sdroutefusion}
Sviatoslav Voloshyn, Bruno K.~W. Martens, Wangxin Liu, Jakob Vink{\aa}s, and Junsheng Fu.
\newblock {SD-RouteFusion}: Ego-trajectory prediction with {SD}-map route conditioning.
\newblock In \emph{International Conference on Information Fusion}, pages 1--9, 2026.

\bibitem[Wan et~al.(2025)Wan, Cui, Du, Yang, Bai, Yi, Li, and Huang]{geminus}
Chi Wan, Yixin Cui, Jiatong Du, Shuo Yang, Yulong Bai, Peng Yi, Nan Li, and Yanjun Huang.
\newblock {GEMINUS}: Dual-aware global and scene-adaptive mixture-of-experts for end-to-end autonomous driving.
\newblock \emph{arXiv preprint arXiv:2507.14456}, 2025.

\bibitem[Wan et~al.(2026)Wan, Wang, Xie, Chang, Liu, Pan, Xu, Zhang, Yuan, and Yang]{onr}
Jiaxu Wan, Xu Wang, Mengwei Xie, Xinyuan Chang, Xinran Liu, Zheng Pan, Mu Xu, Hong Zhang, Ding Yuan, and Yifan Yang.
\newblock Online navigation refinement: Achieving lane-level guidance by associating standard-definition and online perception maps.
\newblock In \emph{International Conference on Learning Representations}, pages 84672--84707, 2026.

\bibitem[Wang et~al.(2022)Wang, Guizilini, Zhang, Wang, Zhao, and Solomon]{detr3d}
Yue Wang, Vitor~Campagnolo Guizilini, Tianyuan Zhang, Yilun Wang, Hang Zhao, and Justin Solomon.
\newblock {DETR3D}: {3D} object detection from multi-view images via {3D}-to-{2D} queries.
\newblock In \emph{Conference on Robot Learning}, pages 180--191. PMLR, 2022.

\bibitem[Weng et~al.(2024)Weng, Ivanovic, Wang, Wang, and Pavone]{paradrive}
Xinshuo Weng, Boris Ivanovic, Yan Wang, Yue Wang, and Marco Pavone.
\newblock {PARA-Drive}: Parallelized architecture for real-time autonomous driving.
\newblock In \emph{Proceedings of the IEEE/CVF Conference on Computer Vision and Pattern Recognition}, pages 15449--15458, 2024.

\bibitem[Wilson et~al.(2021)Wilson, Qi, Agarwal, Lambert, Singh, Khandelwal, Pan, Kumar, Hartnett, Kaesemodel~Pontes, Ramanan, Carr, and Hays]{argoverse2}
Benjamin Wilson, William Qi, Tanmay Agarwal, John Lambert, Jagjeet Singh, Siddhesh Khandelwal, Bowen Pan, Ratnesh Kumar, Andrew Hartnett, Jhony Kaesemodel~Pontes, Deva Ramanan, Peter Carr, and James Hays.
\newblock {Argoverse 2}: Next generation datasets for self-driving perception and forecasting.
\newblock In \emph{Proceedings of the Neural Information Processing Systems Track on Datasets and Benchmarks}, 2021.

\bibitem[Wu et~al.(2022)Wu, Jia, Chen, Yan, Li, and Qiao]{tcp}
Penghao Wu, Xiaosong Jia, Li Chen, Junchi Yan, Hongyang Li, and Yu Qiao.
\newblock Trajectory-guided control prediction for end-to-end autonomous driving: A simple yet strong baseline.
\newblock In \emph{Advances in Neural Information Processing Systems}, pages 6119--6132, 2022.

\bibitem[Xiao et~al.(2021)Xiao, Shao, Hao, Zhang, Chai, Jiao, Li, Wu, Sun, Jiang, Wang, and Yang]{pandaset}
Pengchuan Xiao, Zhenlei Shao, Steven Hao, Zishuo Zhang, Xiaolin Chai, Judy Jiao, Zesong Li, Jian Wu, Kai Sun, Kun Jiang, Yunlong Wang, and Diange Yang.
\newblock {PandaSet}: Advanced sensor suite dataset for autonomous driving.
\newblock In \emph{IEEE International Intelligent Transportation Systems Conference}, pages 3095--3101, 2021.

\bibitem[Xu et~al.(2026)Xu, Lin, Jeon, Feng, Zou, Sun, Gorman, Tolstaya, Tang, White, Sapp, Tan, Hwang, and Anguelov]{waymoe2e}
Runsheng Xu, Hubert Lin, Wonseok Jeon, Hao Feng, Yuliang Zou, Liting Sun, John Gorman, Ekaterina Tolstaya, Sarah Tang, Brandyn White, Ben Sapp, Mingxing Tan, Jyh-Jing Hwang, and Dragomir Anguelov.
\newblock {WOD-E2E}: {Waymo Open Dataset} for end-to-end driving in challenging long-tail scenarios.
\newblock In \emph{Proceedings of the IEEE/CVF Conference on Computer Vision and Pattern Recognition}, 2026.

\bibitem[Yang et~al.(2026{\natexlab{a}})Yang, Lu, Xia, Han, Gao, Zhang, Zhan, Lang, Zheng, and Zhang]{worldrft}
Pengxuan Yang, Ben Lu, Zhongpu Xia, Chao Han, Yinfeng Gao, Teng Zhang, Kun Zhan, Xianpeng Lang, Yupeng Zheng, and Qichao Zhang.
\newblock {WorldRFT}: Latent world model planning with reinforcement fine-tuning for autonomous driving.
\newblock In \emph{Proceedings of the AAAI Conference on Artificial Intelligence}, pages 11649--11657, 2026{\natexlab{a}}.

\bibitem[Yang et~al.(2026{\natexlab{b}})Yang, Chai, Jia, Li, Shao, Zhu, Su, and Yan]{drivemoe}
Zhenjie Yang, Yilin Chai, Xiaosong Jia, Qifeng Li, Yuqian Shao, Xuekai Zhu, Haisheng Su, and Junchi Yan.
\newblock {DriveMoE}: Mixture-of-experts for vision-language-action model in end-to-end autonomous driving.
\newblock In \emph{Proceedings of the IEEE/CVF Conference on Computer Vision and Pattern Recognition}, pages 10678--10688, 2026{\natexlab{b}}.

\bibitem[Yao et~al.(2026)Yao, Li, Lan, Wang, Sun, Alvarez, and Wu]{drivesuprim}
Wenhao Yao, Zhenxin Li, Shiyi Lan, Zi Wang, Xinglong Sun, Jose~M. Alvarez, and Zuxuan Wu.
\newblock {DriveSuprim}: Towards precise trajectory selection for end-to-end planning.
\newblock In \emph{Proceedings of the AAAI Conference on Artificial Intelligence}, pages 11910--11918, 2026.

\bibitem[Ye et~al.(2026)Ye, Zhang, Lin, Sun, Peng, and Gao]{autodrivep3}
Yuqi Ye, Zijian Zhang, Junhong Lin, Shangkun Sun, Changhao Peng, and Wei Gao.
\newblock {AutoDrive-P}$^3$: Unified chain of perception-prediction-planning thought via reinforcement fine-tuning.
\newblock In \emph{International Conference on Learning Representations}, 2026.

\bibitem[Yun et~al.(2026)Yun, Kim, Lee, Lee, Choi, Nam, Jo, and Choi]{carplan}
Junyong Yun, Jungho Kim, ByungHyun Lee, Dongyoung Lee, Sehwan Choi, Seunghyeop Nam, Kichun Jo, and Jun~Won Choi.
\newblock {CarPLAN}: Context-adaptive and robust planning with dynamic scene awareness for autonomous driving.
\newblock \emph{arXiv preprint arXiv:2603.12607}, 2026.

\bibitem[Zheng et~al.(2026)Zheng, Huang, Sun, Li, and Zhao]{drivema}
Weicheng Zheng, Yixin Huang, Qiao Sun, Derun Li, and Hang Zhao.
\newblock {DriveMA}: Driving vision-language-action models with verifiable meta-actions.
\newblock \emph{arXiv preprint arXiv:2605.31271}, 2026.

\bibitem[Zhou et~al.(2026)Zhou, Lin, Wang, Lu, Bai, Liu, Wang, Geiger, and Liao]{hugsim}
Hongyu Zhou, Longzhong Lin, Jiabao Wang, Yichong Lu, Dongfeng Bai, Bingbing Liu, Yue Wang, Andreas Geiger, and Yiyi Liao.
\newblock {HUGSIM}: A real-time, photo-realistic and closed-loop simulator for autonomous driving.
\newblock \emph{IEEE Transactions on Pattern Analysis and Machine Intelligence}, 48\penalty0 (4):\penalty0 4673--4691, 2026.

\bibitem[Zhou et~al.(2025)Zhou, Cai, Zhao, Zhang, Huang, Zhou, and Ma]{autovla}
Zewei Zhou, Tianhui Cai, Seth~Z. Zhao, Yun Zhang, Zhiyu Huang, Bolei Zhou, and Jiaqi Ma.
\newblock {AutoVLA}: A vision-language-action model for end-to-end autonomous driving with adaptive reasoning and reinforcement fine-tuning.
\newblock In \emph{Advances in Neural Information Processing Systems}, 2025.

\bibitem[Zhu et~al.(2025)Zhu, Ma, Wu, Deng, and Liang]{emoeplanner}
Hongbiao Zhu, Liulong Ma, Xian Wu, Xin Deng, and Xiaoyao Liang.
\newblock Scene-adaptive motion planning with explicit mixture of experts and interaction-oriented optimization.
\newblock \emph{arXiv preprint arXiv:2505.12311}, 2025.

\bibitem[Zou et~al.(2025)Zou, Chen, Liao, Zheng, Song, Zhang, Zhang, Liu, and Wang]{diffusiondrivev2}
Jialv Zou, Shaoyu Chen, Bencheng Liao, Zhiyu Zheng, Yuehao Song, Lefei Zhang, Qian Zhang, Wenyu Liu, and Xinggang Wang.
\newblock {DiffusionDriveV2}: Reinforcement learning-constrained truncated diffusion modeling in end-to-end autonomous driving.
\newblock \emph{arXiv preprint arXiv:2512.07745}, 2025.

\end{thebibliography}
}
\clearpage
\appendix
\clearpage

\twocolumn[{%
\begin{center}
{\LARGE\bfseries Supplementary Materials for NaviDrive\par}
\end{center}
\vspace{0.4em}
}]

\noindent{\large\bfseries Contents}\par\smallskip
{\small
\setlength{\parskip}{1pt}
\noindent\textbf{\ref{app:metrics}\enspace Metric Definitions and Model Details}\dotfill\textbf{\pageref{app:metrics}}\par
\noindent\hspace{1em}\ref{app:odyssey_metrics}\enspace Odyssey Metrics\dotfill\pageref{app:odyssey_metrics}\par
\noindent\hspace{1em}\ref{app:hugsim_metrics}\enspace HUGSIM Metric\dotfill\pageref{app:hugsim_metrics}\par
\noindent\hspace{1em}\ref{app:navsim_metrics}\enspace NAVSIM Metric\dotfill\pageref{app:navsim_metrics}\par
\noindent\hspace{1em}\ref{app:implementation}\enspace Architecture and Training Details\dotfill\pageref{app:implementation}\par
\smallskip
\noindent\textbf{\ref{app:supervision}\enspace Navigation Supervision and Augmentation}\dotfill\textbf{\pageref{app:supervision}}\par
\noindent\hspace{1em}\ref{app:meta_labeling}\enspace Navigation Meta-Action Labels\dotfill\pageref{app:meta_labeling}\par
\noindent\hspace{1em}\ref{app:cfn}\enspace Counterfactual Navigation Augmentation\dotfill\pageref{app:cfn}\par
\smallskip
\noindent\textbf{\ref{app:additional_anal}\enspace Additional Analyses}\dotfill\textbf{\pageref{app:additional_anal}}\par
\noindent\hspace{1em}\ref{app:additional_ablations}\enspace Extended Ablation Studies\dotfill\pageref{app:additional_ablations}\par
\noindent\hspace{1em}\ref{app:qualitative}\enspace Extended Qualitative Results\dotfill\pageref{app:qualitative}\par
}
\medskip

\section{Metric Definitions and Model Details}
\label{app:metrics}
\setcounter{equation}{3}
\setcounter{table}{7}

\subsection{Odyssey Metrics}
\label{app:odyssey_metrics}
\noindent\textbf{SD-route Compliance (SDC).}
We map-match the executed trajectory to the road network using a hidden Markov model~\cite{newson2009hidden}. SDC is the percentage of rollouts that remain entirely on the designated SD route:
\begin{equation}
\mathrm{SDC}=\frac{100}{N}\sum_{i=1}^{N}c_i,
\label{eq:app_sdc}
\end{equation}
where $c_i=1$ only if every matched road segment in rollout $i$ belongs to the route.

\par\medskip
\noindent\textbf{Pre-Lane Change Accuracy and Score (PLCA/PLCS).}
At each evaluated intersection, lane preparation receives $s_{ij}=1$ if the ego remains in a route-compatible lane over the final $10\,$m before the stop line, $0.5$ if it enters such a lane within that interval, and $0$ otherwise. Both positive scores require crossing the stop line in a compatible lane. Let $\mathcal{I}_i$ be the evaluated intersections on route $i$ and $\mathcal{E}_i\subseteq\mathcal{I}_i$ those encountered in the rollout. Then
\begin{equation}
\begin{aligned}
\mathrm{PLCA}&=100\frac{\sum_i\sum_{j\in\mathcal{E}_i}s_{ij}}{\sum_i|\mathcal{E}_i|},\\
\mathrm{PLCS}&=100\frac{\sum_i\sum_{j\in\mathcal{E}_i}s_{ij}}{\sum_i|\mathcal{I}_i|}.
\end{aligned}
\label{eq:app_plca}
\end{equation}
PLCS additionally penalizes intersections not reached. Evaluation intersections are selected where the logged driver remains in a route-compatible lane over the final $10\,$m.

\par\medskip
\noindent\textbf{RouteDS.}
RouteDS combines SD-route completion with navigation and safety penalties:
\begin{equation}
\resizebox{0.98\columnwidth}{!}{$\displaystyle
\mathrm{RouteDS}=\frac{100}{N}\sum_{i=1}^{N}\mathrm{RC}^{\mathrm{SD}}_i
P_{\mathrm{PLC},i}P_{\mathrm{SD},i}P_{\mathrm{col},i}
P_{\mathrm{off},i}P_{\mathrm{TL},i},$}
\label{eq:app_routeds}
\end{equation}
where $N$ is the number of rollouts and $\mathrm{RC}^{\mathrm{SD}}_i$ is the route completion before the first route deviation. The penalties $P$ cover pre-lane changes (PLC), route deviation (SD), at-fault collisions (col), off-road or wrong-way travel (off), and traffic-light violations (TL), as defined in Table~\ref{tab:app_routeds_penalties}. $D_{\mathrm{off}}$ and $D_{\mathrm{total}}$ are the off-road or wrong-way distance and the total traveled distance. Unreached intersections incur no $P_{\mathrm{PLC}}$ penalty. A rollout ends at the destination, after $200\,$s, or after deviating more than $30\,$m from the route.

\begin{table}[t]
\centering
\caption{\textbf{Odyssey RouteDS penalties.} Factors are multiplied for repeated violations.}
\label{tab:app_routeds_penalties}
\footnotesize
\setlength{\tabcolsep}{5pt}
\renewcommand{\arraystretch}{1.1}
\begin{tabular}{@{}ll@{}}
\toprule
Factor & Value / penalty \\
\midrule
$P_{\mathrm{PLC}}$ & $\times0.9$ ($s=0.5$); $\times0.7$ ($s=0$) \\
$P_{\mathrm{SD}}$ & $0$ if off-route; $1$ otherwise \\
$P_{\mathrm{col}}$ & $\times0.5$ pedestrian; $\times0.6$ vehicle/bicycle \\
$P_{\mathrm{off}}$ & $1-D_{\mathrm{off}}/D_{\mathrm{total}}$ \\
$P_{\mathrm{TL}}$ & $\times0.7$ per red-light violation \\
\bottomrule
\end{tabular}
\end{table}

\subsection{HUGSIM Metric}
\label{app:other_metrics}
\label{app:hugsim_metrics}
The HUGSIM~\cite{hugsim} Driving Score (HD-Score) averages frame-wise safety and comfort scores, weighted by route completion $R_c$:
\begin{equation}
\mathrm{HD\text{-}Score}=\frac{R_c}{T}\sum_{t=1}^{T}
\mathrm{NC}_t\mathrm{DAC}_t
\frac{5\mathrm{TTC}_t+2\mathrm{COM}_t}{7},
\label{eq:app_hdscore}
\end{equation}
where $T$ is the number of frames, and NC, DAC, TTC, and COM denote no collision, drivable area compliance, time to collision, and comfort. NC and TTC also consider collisions with static background objects.

\subsection{NAVSIM Metric}
\label{app:navsim_metrics}
The Extended PDM Score (EPDMS)~\cite{pseudosim} multiplies rule-compliance scores by a weighted average of progress, safety, and comfort scores:
\begin{equation}
\mathrm{EPDMS}=
\left(\prod_{m\in\mathcal{P}}\widetilde{s}_m\right)
\frac{\sum_{m\in\mathcal{W}}w_m\widetilde{s}_m}
{\sum_{m\in\mathcal{W}}w_m},
\label{eq:app_epdms}
\end{equation}
where $\mathcal{P}=\{\mathrm{NC,DAC,DDC,TLC}\}$ and $\mathcal{W}=\{\mathrm{EP,TTC,LK,HC,EC}\}$. DDC, TLC, EP, LK, HC, and EC denote driving direction compliance, traffic light compliance, ego progress, lane keeping, history comfort, and extended comfort. We use $w_{\mathrm{EP}}=w_{\mathrm{TTC}}=5$ and $w_{\mathrm{LK}}=w_{\mathrm{HC}}=w_{\mathrm{EC}}=2$. Human-reference filtering sets $\widetilde{s}_m=1$ when the human score is zero and otherwise uses the predicted score.

\subsection{Architecture and Training Details}
\label{app:implementation}
Image inputs are padded to $480\times272$ and encoded by DINOv3~\cite{dinov3} ViT-S/16~\cite{vit}. A ViTDet-style~\cite{vitdet} pyramid produces four 256-channel feature maps. The BEV covers $64\times64\,$m at $1\,$m resolution; three temporally aligned BEV frames are fused with four transformer blocks. IntentGuide applies focal loss~\cite{focalloss} ($\gamma=2$) to the output of each of its two decoder layers. Dedicated and generalist experts are trained with the planning and motion losses, which are weighted equally.
The Safety Guardrail is trained to predict NC, PwNC, DAC, and TwDAC scores using PDM-derived targets~\cite{navsim}. At inference, a candidate trajectory is rejected when its predicted NC or PwNC falls below $0.92$ or its predicted DAC or TwDAC falls below $0.1$. If all candidates are rejected, safety filtering is bypassed.

\section{Navigation Supervision and Augmentation}
\label{app:supervision}

\subsection{Navigation Meta-Action Labels}
\label{app:meta_labeling}
We define five meta-actions (left/right turn, left/right lane change, lane keeping) and generate labels for 1,310 \texttt{trainval} logs~\cite{openscene}.
Each maneuver is identified from the ego trajectory and the lane occupied by the ego vehicle in each frame as follows.
\begin{itemize}[leftmargin=*, itemsep=1pt, topsep=2pt]
    \item \textbf{Turn.} A heading change of at least $25^\circ$ is required together with a transition to a different road. Heading changes along a curved road are excluded.
    \item \textbf{Lane change.} A transition between adjacent lanes with similar orientations is required, supported by sustained lateral motion of at least $1.25\,$m.
    \item \textbf{Lane keeping.} Frames outside detected turns and lane changes are labeled as lane keeping.
\end{itemize}
Geometric checks recover maneuvers with incomplete map annotations, and ambiguous cases are visually reviewed.

\subsection{{Counterfactual Navigation Augmentation}}
\label{app:cfn}
To enrich rare lane-change and turn scenarios, CFN Aug modifies logged \texttt{navtrain} scenes~\cite{navsim} in three steps: 1) it identifies the goal lanes that determine the intent of each sample, 2) creates counterfactual scenarios by relocating the ego vehicle or redirecting its route, and 3) generates pseudo-ground-truth trajectories that follow the new intent.

\par\medskip
\noindent\textbf{Goal Lane Identification.}
Goal lanes are the lanes the ego vehicle should drive in to follow the SD route. For example, before a right turn, lanes leading into the right-turn connector are goal lanes, where the ego vehicle can keep its lane. The other lanes are non-goal lanes, where the ego vehicle must change lanes toward the nearest goal lane.
We map the logged route onto the HD lane graph and trace it backward from the route end, marking each lane that leads into a goal lane of the next route segment as a goal lane.
Lane changes are required only when the route-relevant turn or road split lies within $110\,$m, a hyperparameter set to remain within the $120\,$m SD-route input. Beyond this range, all lanes leading to that location are considered goal lanes.

\par\medskip
\noindent\textbf{Counterfactual Scenario Generation.}
\label{app:cfn_scenario}
We detail how Lane Deviation and Route Redirection modify the ego pose and the SD route:
\begin{itemize}[leftmargin=*, itemsep=1pt, topsep=2pt]
    \item \textbf{Lane Deviation.}
    We move the ego vehicle, together with its history, onto the HD-map centerline of a non-goal lane at the same route progress, either on the same road or on a parallel lane inside an intersection.

    \item \textbf{Route Redirection.}
    We redirect the SD route at the upcoming intersection to an exit that the human driver did not take and that requires a turn of at least $30^\circ$.
\end{itemize}
To diversify the initial states, we further perturb both relocated and logged ego poses by up to $\pm4$\,m longitudinally, $\pm2.5$\,m laterally, and $\pm10^\circ$ in heading.
The resulting 65k samples are evenly distributed across the five meta-actions ($1{:}1{:}1{:}1{:}1$, 13k each), which mitigates the dominance of lane keeping in the logged data.

\par\medskip          
\noindent\textbf{Intent-conditioned Trajectory Generation.}
\label{app:cfn_traj}
For each sample, we first place a target point on the goal lane based on the logged ego progress, which determines the path the reference follows: the goal lane for Lane Deviation and the redirected route for Route Redirection. The reference is planned by PDM-Closed~\cite{pdm} toward this point over 8 s and then truncated to 4 s, so that it already slows down for red lights and leading vehicles just beyond the 4 s horizon.
We then use the reference to retrieve a realistic human trajectory from \texttt{navtrain} as the pseudo-ground truth.
Specifically, we consider human trajectories that follow the reference path and remain safe and comfortable in the modified scene, with full scores on NC, DAC, DDC, TLC, TTC, and comfort and $\mathrm{EP}\geq0.5$.
Among them, we select the one whose end pose is closest to that of the reference.

\par
\begin{figure*}[p]
\centering
\includegraphics[width=\textwidth,height=0.9\textheight,keepaspectratio]{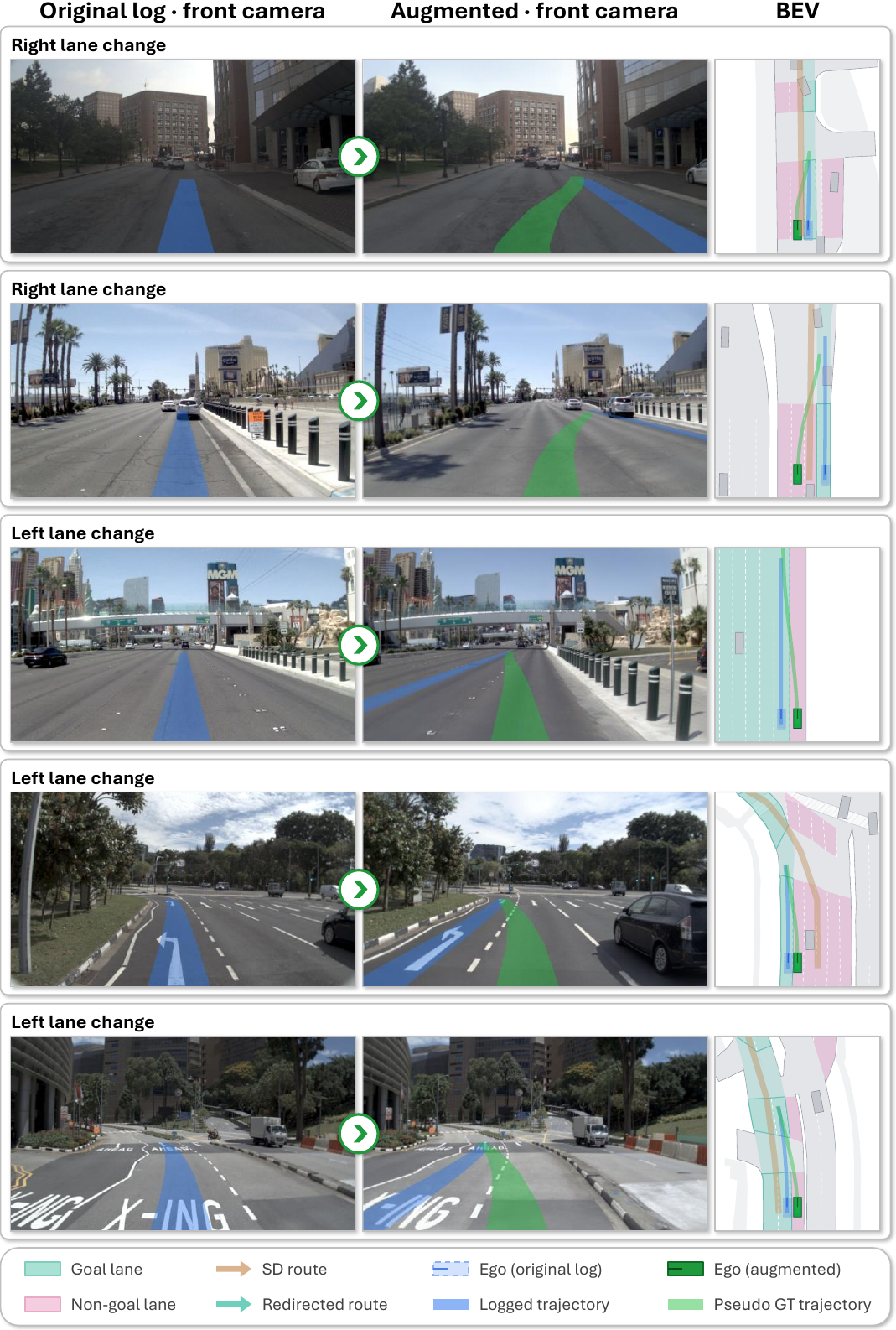}
\caption{\textbf{Lane Deviation samples of CFN Aug.} Each row shows the original front view with the logged trajectory, the augmented front view after the ego is relocated to a non-goal lane, and the BEV. The pseudo-ground-truth trajectory changes lanes from the relocated ego position to the goal lane on the SD route.}
\label{fig:app_cfn_lc_qual}
\end{figure*}

\begin{figure*}[p]
\centering
\includegraphics[width=\textwidth,height=0.9\textheight,keepaspectratio]{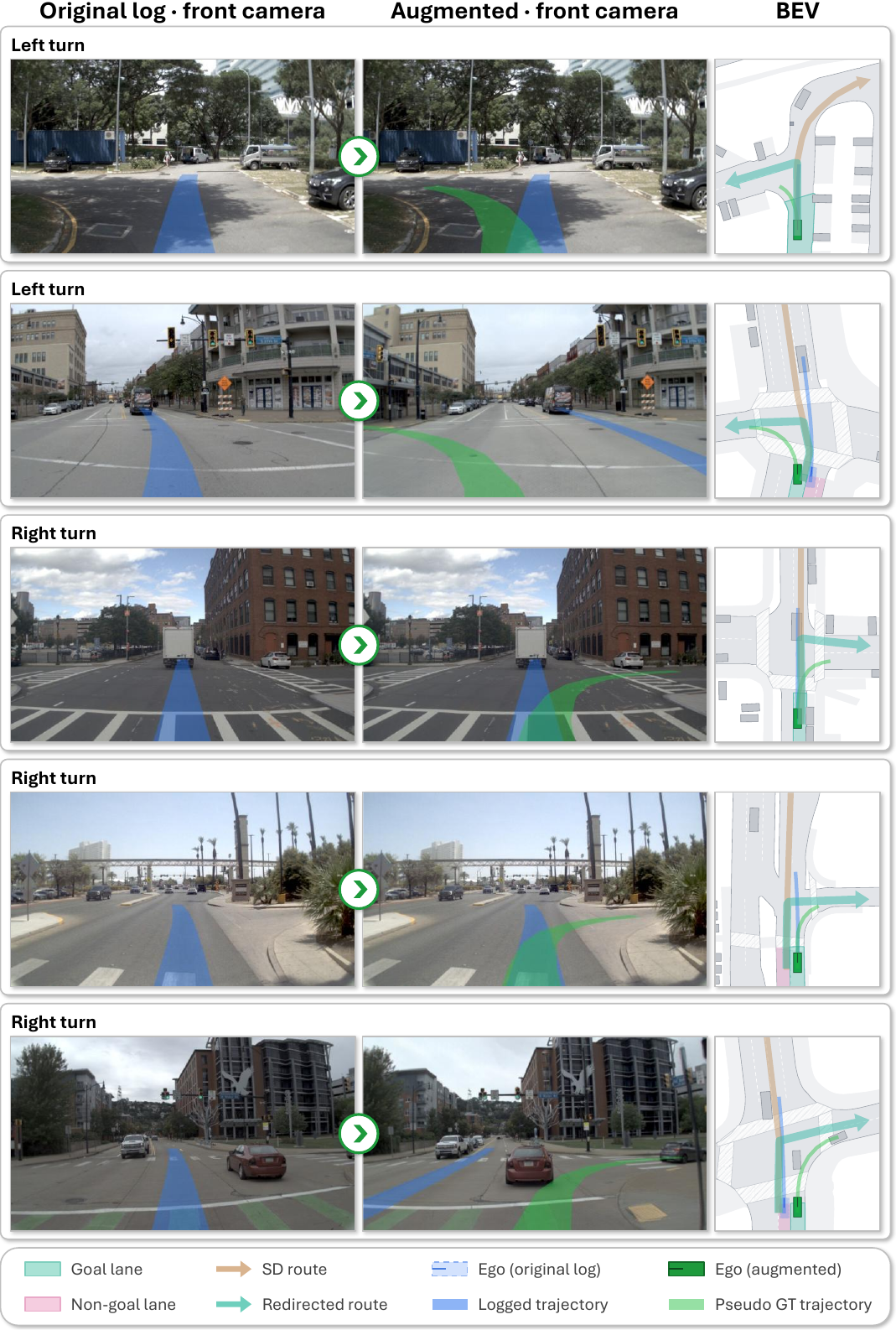}
\caption{\textbf{Route Redirection samples of CFN Aug.} The SD route is changed to a turn the human driver did not take. The pseudo-ground-truth trajectory turns along the redirected route. The ego is relocated only when its original lane does not permit the redirected turn. The layout follows Figure~\ref{fig:app_cfn_lc_qual}.}
\label{fig:app_cfn_turn_qual}
\end{figure*}

\medskip
\noindent\textbf{Qualitative examples.}
Figures~\ref{fig:app_cfn_lc_qual} and~\ref{fig:app_cfn_turn_qual} show the rendered lane-change and turn scenarios. The augmented views largely maintain the surrounding scene while the pseudo-ground-truth trajectories follow the counterfactual navigation objective.

\section{Additional Analyses}
\label{app:additional_anal}
\subsection{Extended Ablation Studies}
\label{app:additional_ablations}
\noindent\textbf{Contribution of the SD Map.}
To examine the effect of the SD map, we train a variant whose Scene Encoder does not fuse the SD-map polylines into the BEV features (Table~\ref{tab:sdmap_ablation}).
Without the SD map, RouteDS and RC drop and collisions increase, but PLCA and PLCS remain similar.

\begin{table}[t]
\centering
\caption{\textbf{Effect of the SD map on Odyssey.}}
\label{tab:sdmap_ablation}
\footnotesize
\setlength{\tabcolsep}{3pt}
\renewcommand{\arraystretch}{1.05}
\begin{tabular}{@{}lrrrrrrr@{}}
\toprule
SD map & RouteDS & RC & SDC & PLCA & PLCS & $P_{\mathrm{col}}$ & $P_{\mathrm{off}}$ \\
\midrule
w/o & 69.8 & 97.1 & 99 & \textbf{95.0} & \textbf{93.9} & 0.78 & 0.96 \\
w/ (Ours) & \textbf{74.4} & \textbf{98.8} & \textbf{100} & 94.7 & 93.0 & \textbf{0.81} & \textbf{0.97} \\
\bottomrule
\end{tabular}
\end{table}

\par\medskip
\noindent\textbf{Effect of Augmentation Scale.}
Increasing CFN Aug from 0 to 65k samples steadily improves RouteDS and PLCS (Table~\ref{tab:augmentation_scale}). The $65$k setting attains $74.4$ RouteDS and $93.0$ PLCS.

\begin{table}[t]
\centering
\caption{\textbf{Effect of CFN Aug scale on Odyssey.}}
\label{tab:augmentation_scale}
\footnotesize
\setlength{\tabcolsep}{7pt}
\renewcommand{\arraystretch}{1.05}
\begin{tabular}{@{}lrrr@{}}
\toprule
Samples & RouteDS & SDC & PLCS \\
\midrule
0 & 55.9 & 96 & 67.7 \\
30k & 64.0 & 97 & 87.5 \\
65k (Ours) & \textbf{74.4} & \textbf{100} & \textbf{93.0} \\
\bottomrule
\end{tabular}
\end{table}

\par\medskip
\noindent\textbf{Comparison of Confidence Measures.}
Table~\ref{tab:fallback_ablation}(a) compares the directional confidence in Eq.~1 of the main paper with two alternatives, using the same trained model and $\tau=0.7$. Both alternatives are normalized to $[0,1]$ over the $K=5$ meta-actions.
\begin{itemize}[leftmargin=*, itemsep=1pt, topsep=2pt]
    \item \textbf{Max.\ Probability~\cite{hendrycks2017baseline}.} The max.\ probability considers only the most probable meta-action.
    $C_{\max}=\frac{p_{\alpha^\star}-1/K}{1-1/K}$
    measures how much the highest probability exceeds the uniform probability $1/K$.
    \item \textbf{Entropy~\cite{lakshminarayanan2017simple}.} The entropy accounts for the probabilities of all meta-actions. $C_{\mathrm{ent}}=1+\frac{1}{\log K}\sum_{\alpha}p_\alpha\log p_\alpha$ measures how concentrated the whole distribution is.
\end{itemize}
The directional confidence achieves the highest RouteDS, RC, and PLCS, which suggests that considering the direction of competing meta-actions is beneficial for expert selection.

\par\medskip
\noindent\textbf{Role of Expert Fallback.}
Table~\ref{tab:fallback_ablation}(b) compares NaviDrive with using only the dedicated experts or only the generalist expert. NaviDrive achieves the highest RouteDS, RC, and PLCS, which suggests that the fallback reduces incorrect expert selection under uncertain predictions and retains the benefit of the dedicated experts otherwise.

\begin{table}[t]
\centering
\caption{\textbf{Ablation study on expert fallback on Odyssey.}}
\label{tab:fallback_ablation}
\footnotesize
\setlength{\tabcolsep}{3pt}
\renewcommand{\arraystretch}{1.05}
\begin{tabular}{@{}lrrrrrrr@{}}
\toprule
Setting & RouteDS & RC & SDC & PLCA & PLCS & $P_{\mathrm{col}}$ & $P_{\mathrm{off}}$ \\
\midrule
\multicolumn{8}{@{}l}{\textit{(a) Confidence measure}} \\
Max.\ probability & 73.9 & 97.5 & 98 & 93.2 & 91.0 & \textbf{0.83} & \textbf{0.97} \\
Entropy & 74.1 & 97.2 & 97 & 93.2 & 91.0 & 0.82 & \textbf{0.97} \\
Ours & \textbf{74.4} & \textbf{98.8} & \textbf{100} & \textbf{94.7} & \textbf{93.0} & 0.81 & \textbf{0.97} \\
\midrule
\multicolumn{8}{@{}l}{\textit{(b) Expert fallback}} \\
Dedicated only & 73.0 & 95.5 & \textbf{100} & 93.3 & 88.4 & \textbf{0.83} & \textbf{0.97} \\
Generalist only & 71.7 & 97.1 & 99 & 93.2 & 91.0 & 0.81 & \textbf{0.97} \\
Ours & \textbf{74.4} & \textbf{98.8} & \textbf{100} & \textbf{94.7} & \textbf{93.0} & 0.81 & \textbf{0.97} \\
\bottomrule
\end{tabular}
\end{table}

\par\medskip
\noindent\textbf{Accuracy of Meta-Action Prediction.}
NaviDrive selects an expert based on the predicted meta-action, so accurate prediction is important. We evaluate this prediction on CFN Aug samples generated from the held-out NAVSIM~\cite{navsim} \texttt{navtrain} validation logs. Because several actions can be valid in the same scene, we accept any meta-action that keeps the ego on the route. NaviDrive achieves $90.6\%$ accuracy, compared with $75.6\%$ without CFN Aug (Table~\ref{tab:ma_accuracy_all}). This suggests that the predicted meta-action is reliable in most scenes, and the fallback further improves RouteDS by handling uncertain predictions (Table~\ref{tab:fallback_ablation}(b)).

\begin{table}[t]
\centering
\caption{\textbf{Meta-action prediction accuracy on held-out validation logs.}}
\label{tab:ma_accuracy_all}
\footnotesize
\setlength{\tabcolsep}{6pt}
\renewcommand{\arraystretch}{1.05}
\begin{tabular}{@{}lr@{}}
\toprule
Training & Accuracy (\%) \\
\midrule
w/o CFN Aug & 75.6 \\
w/ CFN Aug (65k) & \textbf{90.6} \\
\bottomrule
\end{tabular}
\end{table}

\subsection{Extended Qualitative Results}
\label{app:qualitative}
\begin{figure*}[t]
    \centering
    \includegraphics[width=0.7\textwidth]{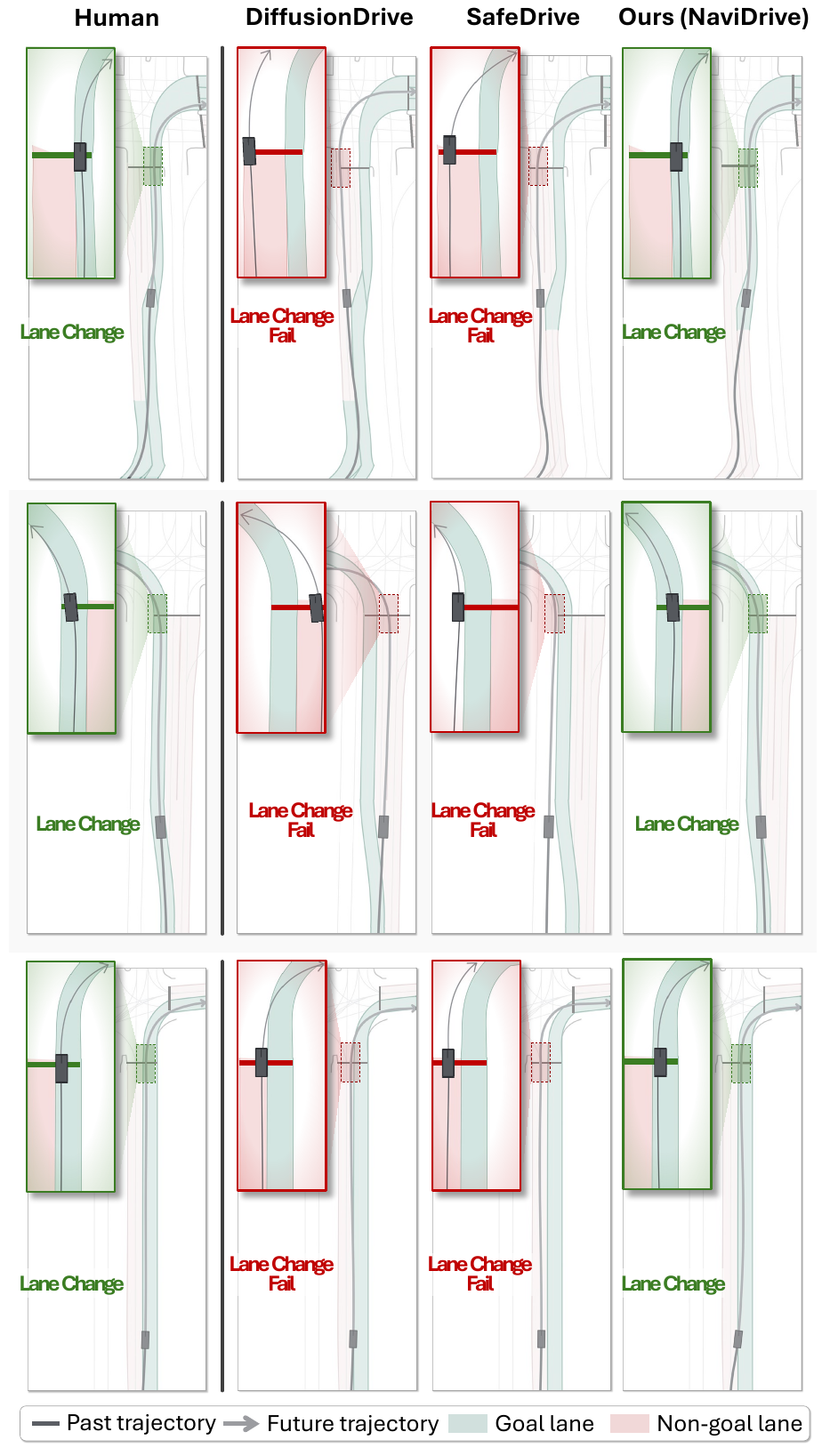}
    \caption{\textbf{Pre-lane change behavior of different planners before intersection turns.}
     NaviDrive moves into the goal lane in advance, consistent with the human driver. In contrast, DiffusionDrive~\cite{diffusiondrive} and SafeDrive~\cite{safedrive} approach the turn from non-goal lanes.}
    \label{fig:app_pre_lc}
\end{figure*}

\begin{figure*}[p]
    \centering
    \includegraphics[width=\textwidth,height=0.9\textheight,keepaspectratio]{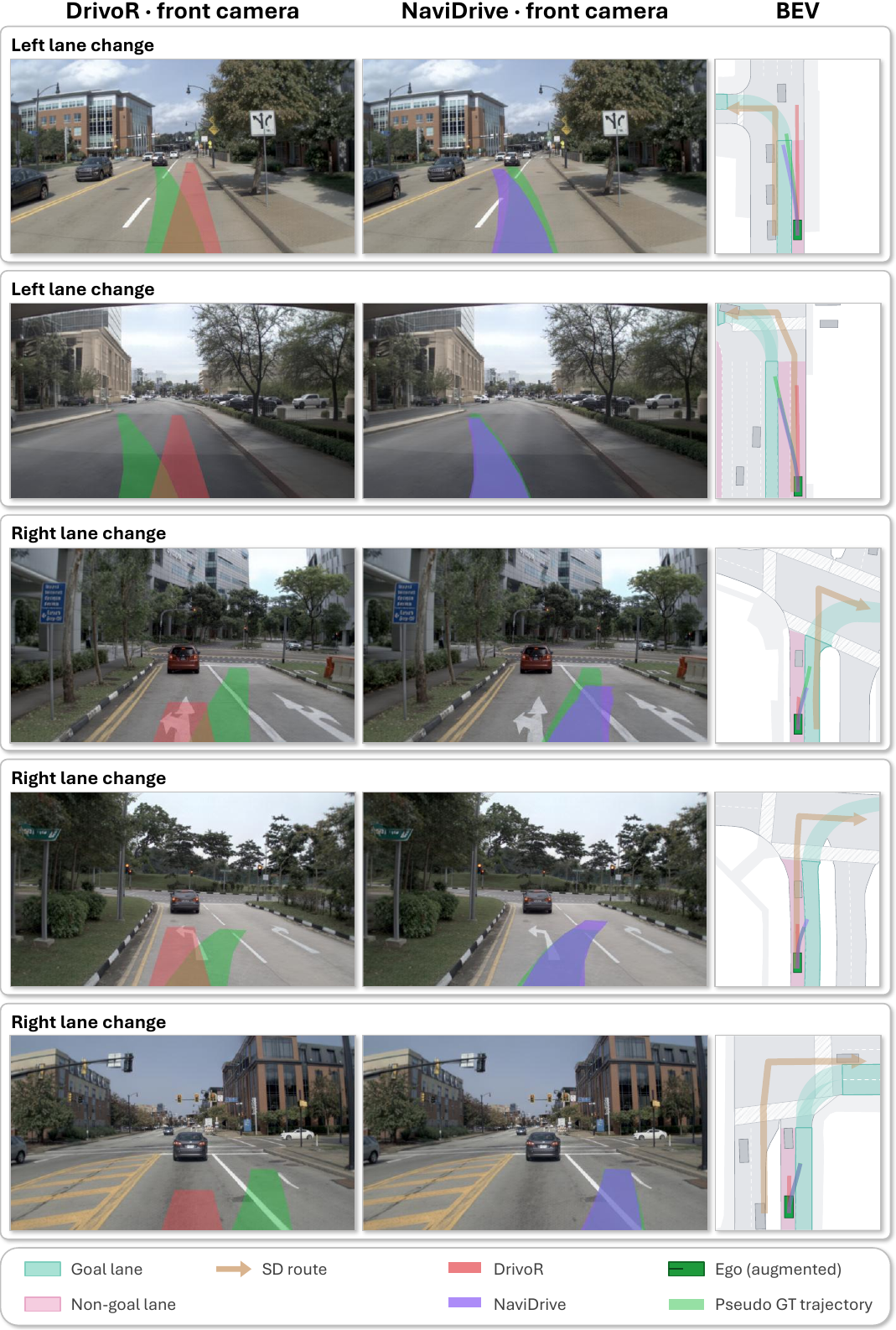}
    \caption{\textbf{Comparison of DrivoR and NaviDrive on Lane Deviation scenarios.}
    In held-out validation logs, the ego is relocated to a non-goal lane and must return to the goal lane. Both models are trained with CFN Aug. DrivoR~\cite{drivor} remains in its current lane, whereas NaviDrive changes lanes in line with the pseudo-ground-truth trajectory.}
    \label{fig:app_drivor_lc_qual}
\end{figure*}

\begin{figure*}[p]
    \centering
    \includegraphics[width=\textwidth,height=0.9\textheight,keepaspectratio]{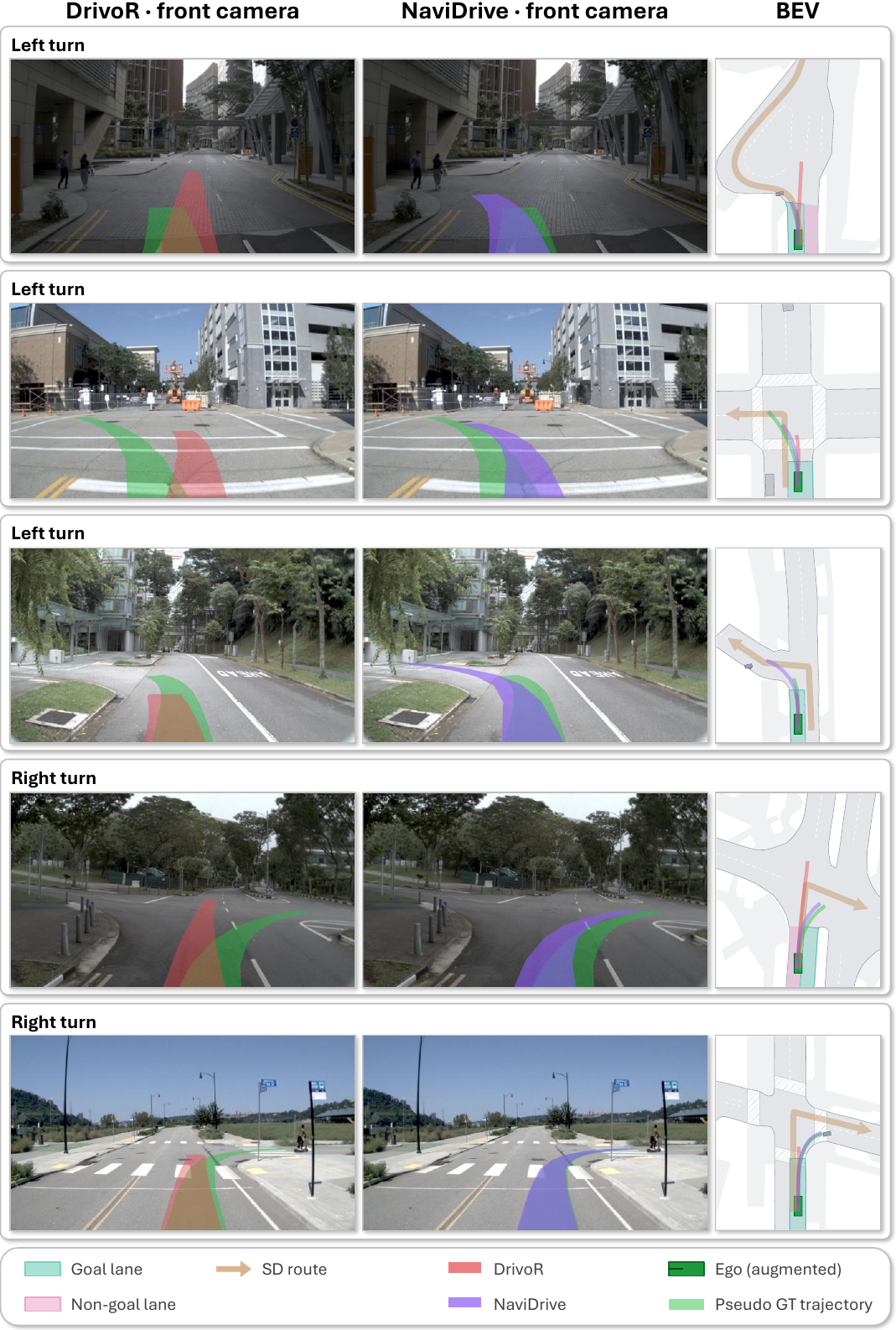}
    \caption{\textbf{Planned trajectories of DrivoR and NaviDrive under Route Redirection.}
    In held-out validation logs, the SD route is redirected to a left or right turn. Both models are trained with CFN Aug. DrivoR~\cite{drivor} tends to continue along its original direction, whereas NaviDrive follows the redirected route.}
    \label{fig:app_drivor_turn_qual}
\end{figure*}

\begin{figure*}[t]
    \centering
    \includegraphics[width=0.7\textwidth]{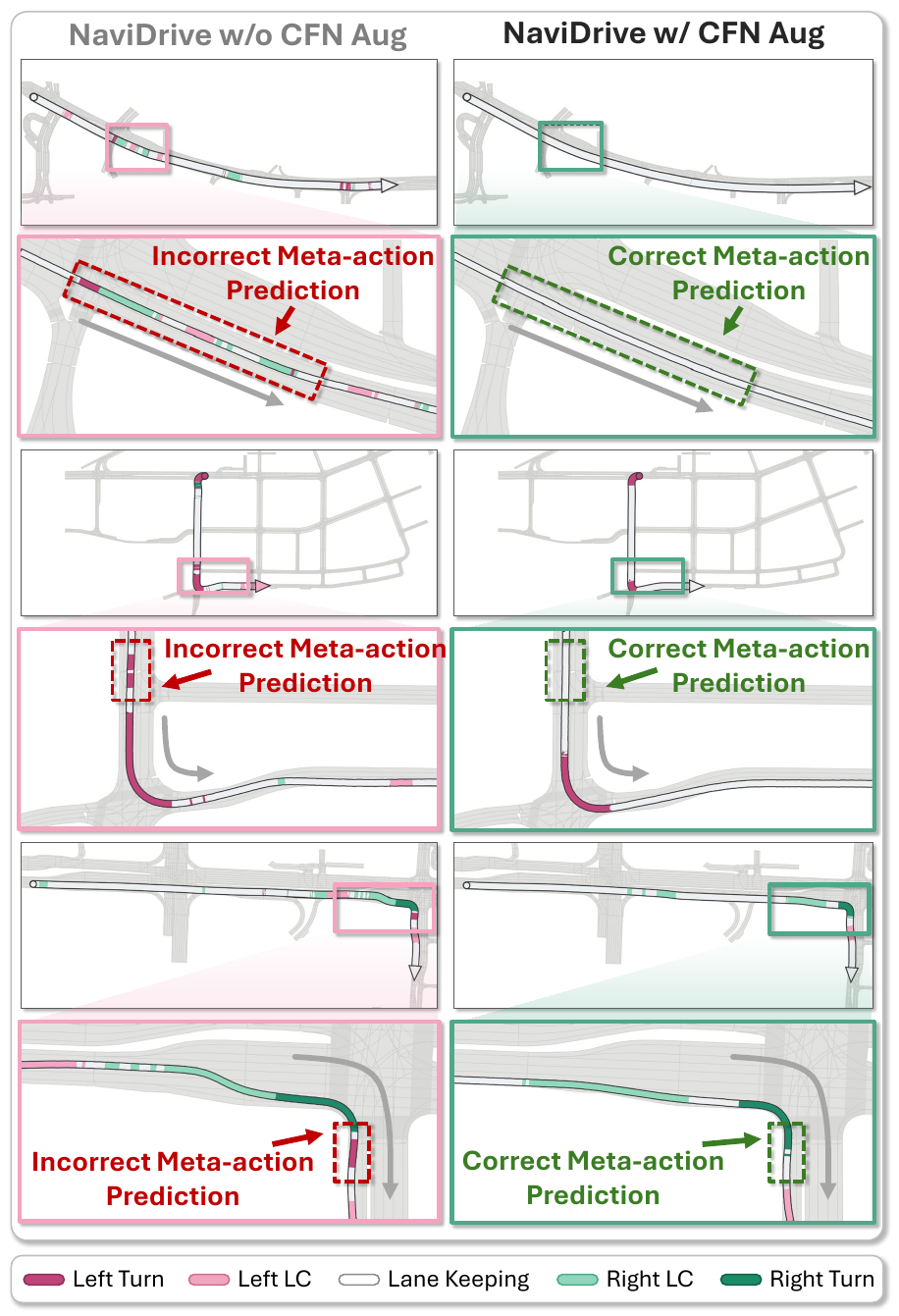}
    \caption{\textbf{Impact of CFN Aug on the consistency of meta-action predictions.}
    Trajectory colors denote the predicted meta-actions. Without CFN Aug, predictions often switch to actions inconsistent with the route. CFN Aug yields more consistent predictions throughout the maneuver.}
    \label{fig:app_meta_action_predictions}
\end{figure*}

\begin{figure*}[t]
    \centering
    \includegraphics[width=0.7\textwidth]{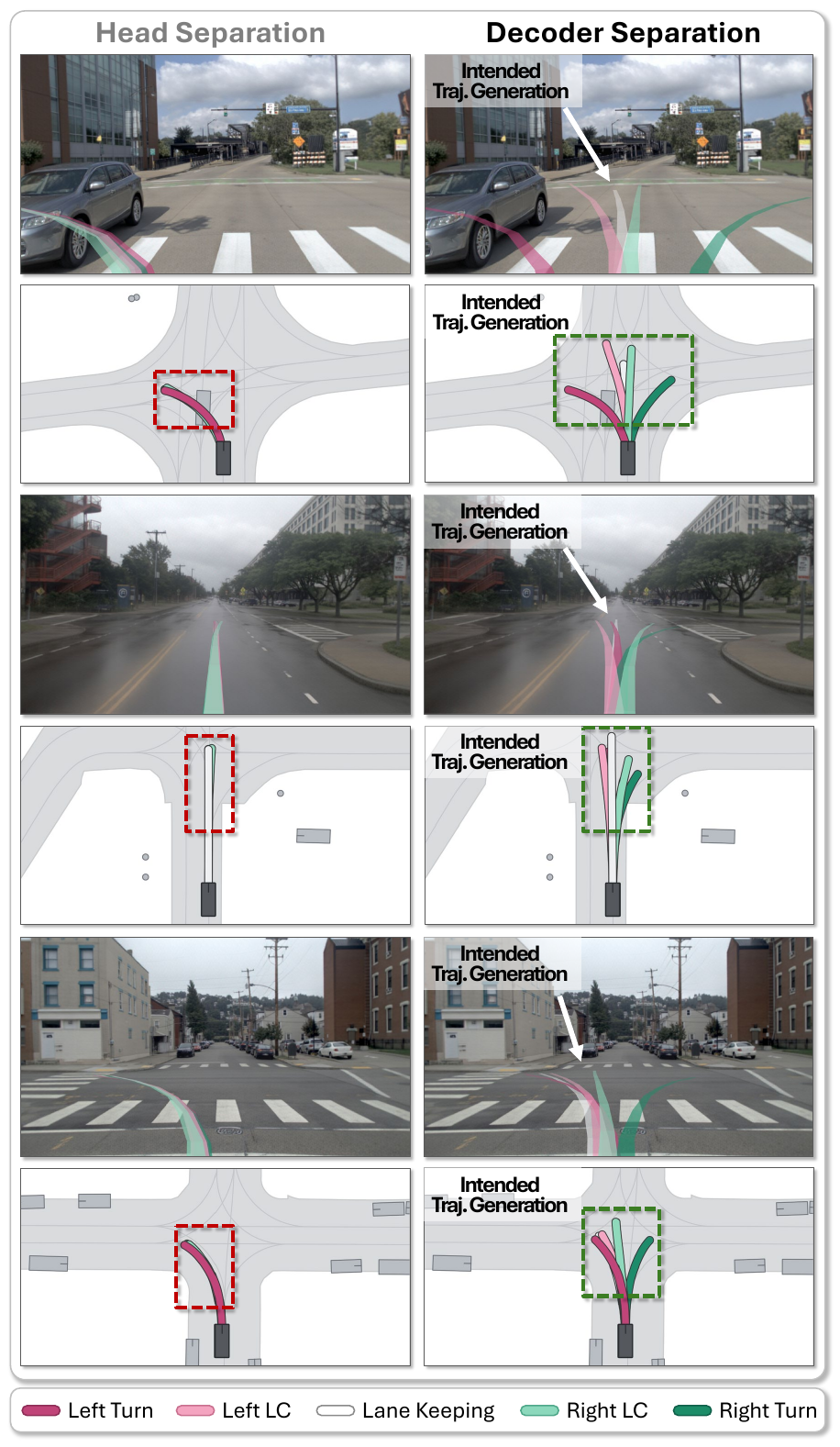}
    \caption{\textbf{Intent-conditioned trajectories under different expert separation strategies.}
    For each scene, trajectories are generated from the same ego state under different meta-actions. Head separation produces largely overlapping trajectories, whereas decoder separation produces trajectories that reflect each intended maneuver and remain within the road structure.}
    \label{fig:app_expert_separation}
\end{figure*}

\begin{figure*}[t]
    \centering
    \includegraphics[width=0.85\textwidth]{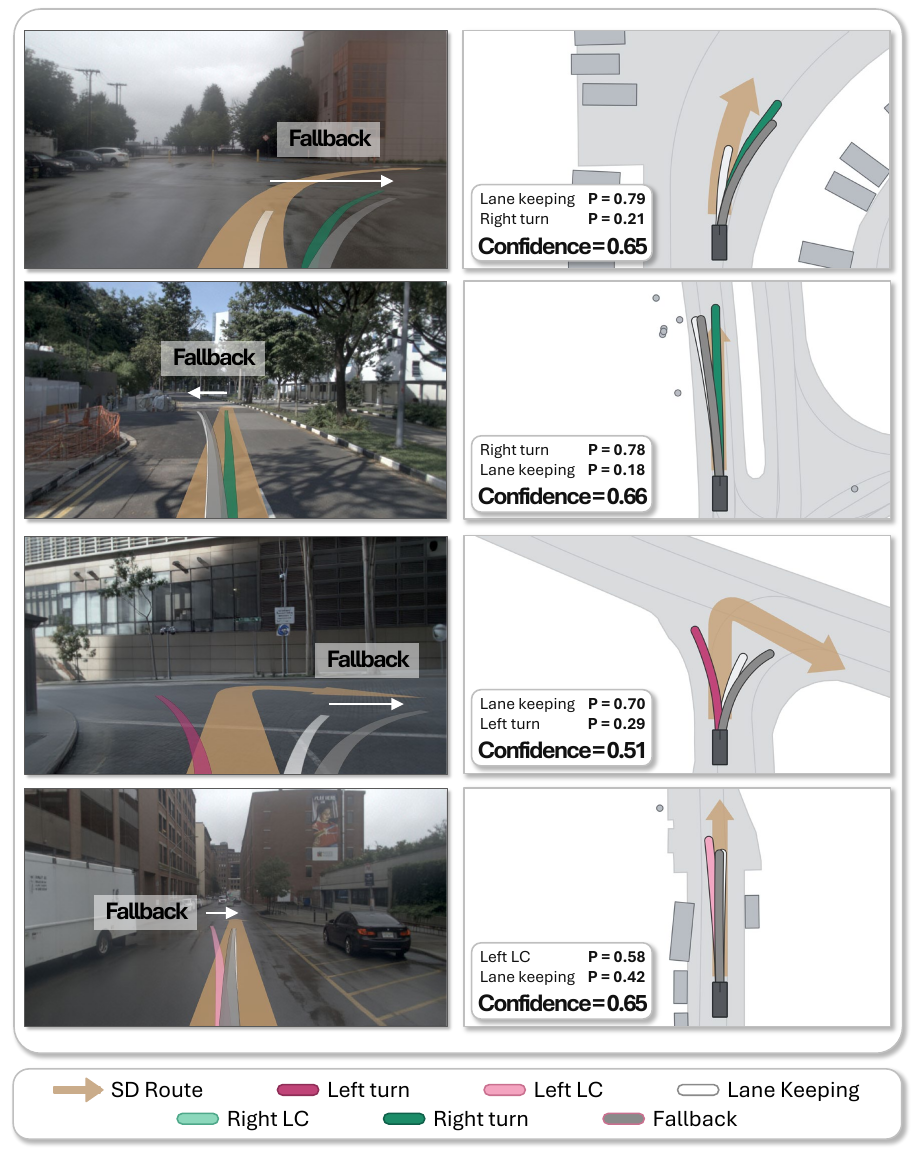}
    \caption{\textbf{Examples of generalist fallback under uncertain meta-action predictions.}
    Each scene shows the two most probable meta-actions and the resulting confidence. When the confidence is below $\tau=0.7$, NaviDrive replaces the selected dedicated expert with the generalist expert, whose trajectory better follows the SD route.}
    \label{fig:app_fallback}
\end{figure*}

\begin{figure*}[t]
    \centering
    \includegraphics[width=0.85\textwidth]{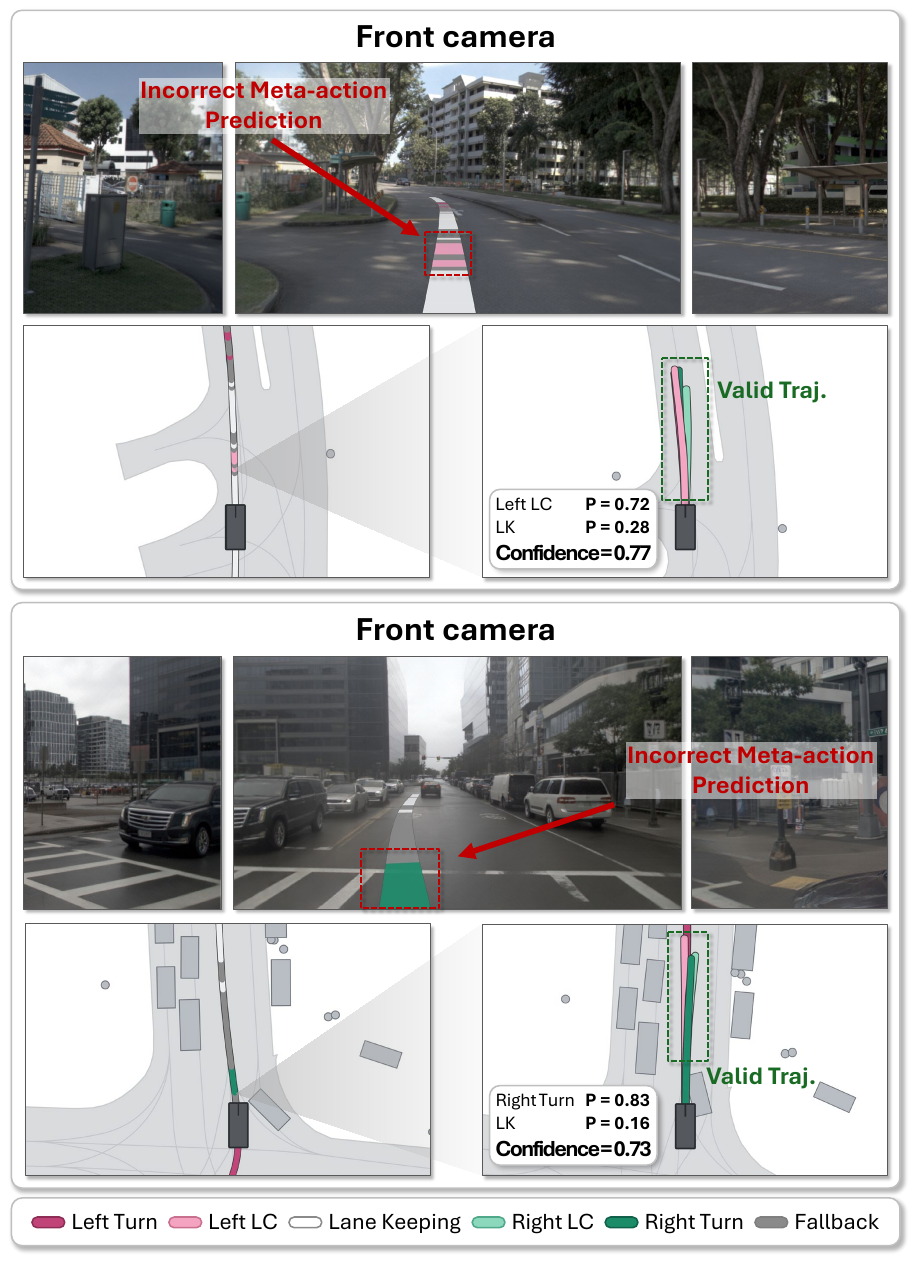}
    \caption{\textbf{Robustness of NaviDrive to incorrect meta-action predictions.}
    Each scene shows an incorrect prediction that does not trigger the fallback. The selected dedicated expert still generates a valid trajectory, and NaviDrive remains on the road and continues along the route.}
    \label{fig:app_ma_error}
\end{figure*}

We provide additional qualitative results on route following and the individual components of NaviDrive. Figures~\ref{fig:app_pre_lc}--\ref{fig:app_drivor_turn_qual} compare NaviDrive with other planners on pre-lane changes and counterfactual navigation scenarios. Figures~\ref{fig:app_meta_action_predictions} and~\ref{fig:app_expert_separation} examine the effects of CFN Aug and expert separation. Figures~\ref{fig:app_fallback} and~\ref{fig:app_ma_error} present driving behavior under uncertain and incorrect meta-action predictions.

\end{document}